\documentclass[10pt,twocolumn,letterpaper]{article}

\usepackage[T1]{fontenc}
\usepackage[pagenumbers]{cvpr}

\usepackage{flushend}

\makeatletter
\renewcommand\paragraph{\@startsection{paragraph}{4}{\z@}%
  {1.2ex \@plus 0.25ex \@minus 0.15ex}%
  {-1em}%
  {\normalfont\normalsize\bfseries}}
\makeatother

\definecolor{cvprblue}{rgb}{0.21,0.49,0.74}
\usepackage[pagebackref,breaklinks,colorlinks,allcolors=cvprblue]{hyperref}

\usepackage{xurl}
\usepackage{graphicx}
\graphicspath{{figure/}}
\usepackage{booktabs}
\usepackage{multirow}
\usepackage{amsmath,amssymb}
\usepackage{xcolor}
\usepackage{enumitem}
\usepackage{fontawesome5}

\newcommand{\cmark}{\checkmark}
\newcommand{\xmark}{\ensuremath{\times}}
\newcommand{\name}{StreamSearch}
\newcommand{\bench}{\name{}}

\title{\textbf{\name{}:} What to Search and When to Answer in Streaming Video}
\author{%
Fang Liu$^{1}$ \quad Huankang Guan$^{2}$ \quad Peiwen Sun$^{3}$ \quad Ke Xu$^{4}$ \quad Yang Bo$^{2}$\\
Dunyuan Xu$^{3}$ \quad Xintong Guo$^{2}$ \quad Shuhan LI$^{2}$ \quad Zhenqi He$^{5}$ \quad Yuhao LIU$^{1}$\\
Jinpeng Chen$^{6}$ \quad Gerhard Petrus Hancke$^{1}$ \quad Rui Liu$^{2,\dagger}$ \quad Rynson WH Lau$^{7,\dagger}$\\[0.5em]
\normalsize $^{1}$City University of Hong Kong \quad $^{2}$Huawei Technologies Ltd.\\
\normalsize $^{3}$The Chinese University of Hong Kong \quad $^{4}$University of Science and Technology of China\\
\normalsize $^{5}$The Hong Kong University of Science and Technology \quad $^{6}$ModelBest\\
\normalsize $^{7}$City University of Hong Kong (Dongguan)
}
\hypersetup{
    pdftitle={StreamSearch: What to Search and When to Answer in Streaming Video},
    pdfauthor={Fang Liu, Huankang Guan, Peiwen Sun, Ke Xu, Yang Bo, Dunyuan Xu, Xintong Guo, Shuhan LI, Zhenqi He, Yuhao LIU, Jinpeng Chen, Gerhard Petrus Hancke, Rui Liu, Rynson WH Lau}
}

\begin{document}
\maketitle
\begingroup
\renewcommand{\thefootnote}{\fnsymbol{footnote}}
\footnotetext[2]{Corresponding authors.}
\endgroup
\begin{abstract}
From mobile camera assistance to wearable companions, users interacting over live audiovisual streams often ask about in-stream entities while seeking open-world facts absent from the video itself.
Because the visual or spoken cue identifying the target may lie in past history, appear at query time, or emerge only in future frames, an assistant must jointly decide \emph{what to search} and \emph{when to answer}.
Yet existing streaming systems and benchmarks assume answers are contained in the video, while video search benchmarks operate offline on complete videos without online timing constraints.
We present \textbf{\bench{}}, spanning 821 open-ended questions across \textbf{Backward}, \textbf{Instant}, and \textbf{Future} regimes over 495 videos, built via a four-stage QA generation and tool-replay verification pipeline and evaluated in a causal stream-inspection and web-search environment under strict response windows.
Across 12 general-purpose and streaming-specialized MLLMs (21 Direct Answer and Zero-shot Agentic runs), enabling tools and their instructions improves models by $15.56$ Overall points on average across nine paired comparisons, yet the strongest system reaches only $60.63/100$, exposing family-asymmetric gains under tool-enabled prompting and a persistent decoupling between online response timing and grounded multi-step retrieval.
Code and data will be released at \href{https://fawnliu.github.io/project/streamsearch/index.html}{\faGlobeAmericas{}homepage}.
\end{abstract}

\section{Introduction}
\label{sec:intro}

\begin{figure*}[t]
\centering
\includegraphics[width=\linewidth]{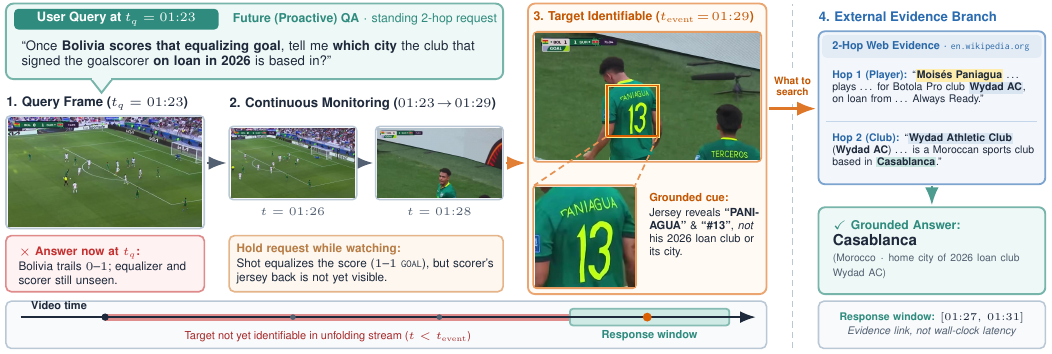}
\vspace{-4pt}
\caption{\textbf{What to search and when to answer in \bench{}.}
Given a standing \textbf{Future} query issued at $t_q$ before the target event occurs (1), answering immediately forces an ungrounded guess.
The assistant must monitor the unfolding stream (2) until the goalscorer's jersey cue becomes identifiable at $t_{\mathrm{event}}$ (3), revealing \emph{what to search} while the stream itself omits the requested fact, and then chain two open-web lookups (\emph{Paniagua} $\rightarrow$ \emph{Wydad AC} $\rightarrow$ \emph{Casablanca}) to answer within the response window (4).}
\label{fig:teaser}
\end{figure*}

Recent advances in Multimodal Large Language Models (MLLMs) have substantially strengthened visual, audio, and long-context reasoning.
Frontier proprietary systems such as the GPT series~\citep{hurst2024gpt,openaigpt55,openaigpt56}, the Gemini family~\citep{comanici2025gemini,gemini3pro2025,gemini3.1pro2025,gemini38flash}, Claude~\citep{claudeopus48}, and Doubao-Seed~\citep{seed2026vision,seed2026seed2}, together with open-weight models including Qwen3-VL~\citep{Qwen3-VL}, Qwen3.5~\citep{qwen35blog}, InternVL 3.5~\citep{wang2025internvl3}, and Kimi-k3~\citep{team2026kimi}, achieve strong performance across static image analysis and offline video understanding~\citep{fu2025video,wu2024longvideobench,zhou2025mlvu}.
However, most general-purpose MLLMs assume pre-recorded offline inputs where the entire video is available from the start.
To support real-world interactive scenarios such as smartphone camera assistance, wearable companions, and live tutoring, recent streaming video models~\citep{chen2024videollm,qian2025dispider,zhang2025flashvstream,xu2025streamingvlm,wang2025mmduet2} and omnimodal assistants, including Qwen3-Omni~\citep{xu2025qwen3omnitechnicalreport}, MiniCPM-o~\citep{cui2026minicpm}, JoyAI-VL-Interaction~\citep{yao2026joyai}, and MOSS-VL-Realtime~\citep{wang2026mossvl}, process incoming audiovisual signals strictly in chronological order up to the current timestamp, deciding online whether to respond immediately or remain silent until sufficient evidence appears.

Yet existing streaming assistants focus almost exclusively on questions whose answers are contained within the video itself.
In live interactions, however, users often ask about entities in the stream while requesting open-world facts absent from the video itself, such as ``\textit{Which city is the next goalscorer's loan club based in?}'' during a live match (Fig.~\ref{fig:teaser}).
More broadly, because future frames remain unseen under causal access, the visual or spoken cue identifying \emph{which entity to look up} may lie in earlier stream history, appear fleetingly at query time, or emerge only after further watching: answering prematurely before a future cue arrives forces an ungrounded guess~\citep{lu2026phostream}, yet even once the referent appears, the stream itself omits the requested fact.
Grounded streaming assistance thus couples two interdependent decisions: \emph{what to search} from past, current, or newly arriving cues, and \emph{when to answer} once both the in-stream referent and external evidence are resolved.

Existing benchmarks leave this coupled capability unaddressed.
Current streaming video benchmarks cover online perception and multi-turn recall~\citep{lin2024streamingbench,huang2025online,niu2025ovo,yang2025svbench,xun2025rtv,lin2026ost}, situated guidance~\citep{panchal2024say_QEVD,livecook_nips25}, and proactive or mobile interaction~\citep{wang2025omnimmi,wang2025proactivevideoqa,lu2026phostream}, yet assume answers are contained within the video, where observing the relevant clip suffices without external lookup.
Conversely, multimodal search agents~\citep{wu2025mmsearch,narayan2025deepmmsearch,geng2025webwatcher,chen2026opensearch} and open-world search benchmarks over static images~\citep{jiang2024mmsearch,tao2025mmsearch_plus} or videos~\citep{liu2026watching_videodr,gao2026videosearcher,VideoGAIA} require external web synthesis beyond video-only reasoning~\citep{wang2024videoagent,yuan2025VideoDeepResearch,zhang2026deep}, but operate offline with the complete image or video available at query time.
With unrestricted access to all timestamps and no online response windows, offline search protocols eliminate the need to recover vanished cues from earlier stream history or hold a standing request while watching incoming frames to discover \emph{what to search}.

To study this problem systematically, we present \textbf{\bench{}}, a benchmark for grounded open-web search in online streaming video.
Built over 495 videos averaging 26.2\,min (median 21.0\,min; Fig.~\ref{fig:dataset_stats}), \bench{} comprises 821 open-ended questions across three temporal regimes: \textbf{Backward} (127 QA, 15.5\%), recovering earlier cues before querying the web; \textbf{Instant} (238 QA, 29.0\%), grounding currently observable visual or speech cues within an immediate window; and \textbf{Future} (456 QA, 55.5\%), monitoring incoming frames until the triggering event occurs and reveals the cue identifying the retrieval target.

Constructing reliable search-dependent streaming QA is non-trivial, as naive generation easily leaks target identities in question wording, asks facts already stated in the stream, violates future causality, or relies on unverified web claims.
We therefore propose a four-stage data generation and verification pipeline (Fig.~\ref{fig:pipeline}):
(a) \emph{video collection and preprocessing} standardizes raw videos into timestamp-aligned clips;
(b) \emph{video captioning} combines shot detection, ASR, OCR, visual recognition, and audio-event analysis to build shot-aligned multimodal captions;
(c) \emph{search-dependent QA construction} extracts timed searchable anchors to synthesize Backward, Instant, and Future candidates with evidence windows, then screens candidates with localized media and anti-leakage checks alongside independent external web verification; and
(d) \emph{tool-assisted answerability validation} executes multi-step stream inspection and web retrieval with the reference answer hidden, replays saved tool calls in fresh sessions to check reproducibility, and passes retained items through post-verification human review for ambiguous references, premature cues, and unsupported answers.
To evaluate models under realistic streaming constraints, we pair native \emph{Direct Answer} inference with a \emph{Zero-shot Agentic} protocol in a shared causal tool-execution environment restricted to the stream observed so far, exposing historical stream inspection and multimodal web retrieval under strict Backward/Instant and Future response-window gating.

We evaluate 12 general-purpose and streaming-specialized MLLMs across 21 \emph{Direct Answer} and \emph{Zero-shot Agentic} configurations on \bench{}.
Across nine paired comparisons, enabling causal tools and their instructions improves Overall performance by $15.56$ points on average, yet substantial headroom remains, with the strongest model reaching only $60.63/100$.
Gains under tool-enabled prompting are markedly asymmetric across families: general-purpose MLLMs improve broadly across all three regimes (though Future remains their primary bottleneck), whereas paired streaming-specialized models gain primarily on Future while remaining largely flat on Backward and Instant.
Crucially, higher scores can reflect shifts in response timing rather than tool retrieval alone: for example, JoyAI-VL-Interaction gains $+16.89$ points on Future while executing tools on only seven questions across the entire benchmark, as its in-window coverage jumps from $32.24\%$ to $76.97\%$.
Decomposing Future performance into in-window coverage and conditional accuracy, together with trajectory diagnostics and controlled Future ablations, exposes a persistent decoupling between online response timing and grounded retrieval: general-purpose MLLMs verify external facts effectively when triggered at the target moment but frequently fail on response timing and cue grounding, whereas streaming-specialized models maintain steadier timing yet struggle to invoke and orchestrate multi-step search.

Our contributions are threefold:
\begin{itemize}[leftmargin=1.2em,itemsep=0.18em,topsep=0.20em]
    \item \textbf{Streaming open-web search benchmark.} We formulate grounded open-web retrieval in online streaming video, coupling \emph{what to search} with \emph{when to answer}, and introduce \bench{}, spanning 821 open-ended questions across Backward, Instant, and Future regimes over 495 videos.
    \item \textbf{Search-dependent data pipeline and causal evaluation.} We build a four-stage QA generation and verification pipeline combining localized media checks, external web verification, fresh-session tool replay, and human review, paired with a causal stream-inspection and web-search environment under strict response windows.
    \item \textbf{Comprehensive empirical and diagnostic analysis.} Evaluating 12 general-purpose and streaming-specialized MLLMs across 21 Direct Answer and Zero-shot Agentic runs, we reveal family-asymmetric gains and a persistent decoupling between timing and retrieval, and use controlled ablations (Sec.~\ref{sec:controlled_studies}) to separate the effects of response timing, stream inspection, speech, and web retrieval.
\end{itemize}

\section{Related Work}
\label{sec:related}

\paragraph{Multimodal large language models.}
Recent MLLMs combine visual perception, speech processing, and long-context reasoning.
Models such as GPT~\citep{hurst2024gpt,singh2025openai,openaigpt55,openaigpt56}, Gemini~\citep{comanici2025gemini,gemini3pro2025,gemini3.1pro2025,gemini35flash,gemini38flash}, Claude~\citep{claudeopus48}, and Doubao-Seed~\citep{seed2025vision,seed2026vision,seed2026seed2} achieve strong performance across visual text recognition~\citep{mathew2021docvqa,fu2024ocrbenchv2improvedbenchmark}, mathematical and spatial reasoning~\citep{zhang2024mathverse,wu2025spatial,sun2025spacevista}, and offline video comprehension~\citep{Li2023MVBenchAC,wu2024longvideobench,fu2025video,zhou2025mlvu}.
Open-weight series including Qwen-VL/Qwen3.5~\citep{Qwen2.5-VL,Qwen3-VL,qwen35blog}, InternVL 3.5~\citep{wang2025internvl3}, and Kimi-k3~\citep{team2026kimi}, alongside efficient and video-centric architectures~\citep{wu2024deepseek,yu2025minicpm,li2026videochat3} and omnimodal models such as Qwen-Omni~\citep{xu2025qwen25omnitechnicalreport,xu2025qwen3omnitechnicalreport}, likewise demonstrate competitive multimodal understanding.
Nevertheless, general-purpose MLLMs are primarily optimized for turn-based offline inputs and exhibit strong early-response bias when deployed over unfolding streams where decisive cues arrive later~\citep{lu2026phostream}.

\paragraph{Streaming video models and benchmarks.}
Streaming video architectures enable temporally aligned dialogue, asynchronous perception--reaction, and continuous stream processing~\citep{chen2024videollm,qian2025dispider,xu2025streamingvlm,li2025lion,ding2025streammind,Yao2025TimeChatOnline,zhang2025flashvstream}, while proactive and full-duplex assistants such as MiniCPM-o~\citep{cui2026minicpm}, JoyAI-VL-Interaction~\citep{yao2026joyai}, MOSS-VL-Realtime~\citep{wang2026mossvl}, and AURA~\citep{lu2026aura} explicitly regulate silence versus autonomous response timing~\citep{Wang2024MMDuet,wang2025mmduet2,wang2025streambridge,yang2025livestar,sun2026x}.
Streaming benchmarks evaluate online perception, historical recall, situated guidance, and proactive responding~\citep{lin2024streamingbench,huang2025online,niu2025ovo,yang2025svbench,xun2025rtv,lin2026ost,wang2025omnimmi,wang2025proactivevideoqa,panchal2024say_QEVD,livecook_nips25,shen2026simple}.
PhoStream~\citep{lu2026phostream} imposes strict response windows on questions answerable from the stream.
StreamArena~\citep{zhang2026streamarena} evaluates web search at query time and reserves response windows for proactive alerts.
For Future questions in \bench{}, the event that identifies the search target also determines the response window.

\paragraph{Agentic video understanding and multimodal search.}
Recent agentic frameworks iteratively localize keyframes or retrieve episodic context \emph{within} long videos~\citep{wang2024videoagent,yuan2025VideoDeepResearch,zhang2025thinking,zhang2026deep,yang2025egolife,long2025seeing_m3agent,lin2026hippomm}, remaining bounded by video-internal information.
To acquire external knowledge, multimodal tool-augmented and search agents combine visual region inspection with iterative web retrieval~\citep{hong2025deepeyesv2,wu2025mmsearch,narayan2025deepmmsearch,geng2025webwatcher,huang2026visiondeepresearch,chen2026opensearch}, evaluated primarily on static-image search benchmarks such as MMSearch~\citep{jiang2024mmsearch} and MMSearch-Plus~\citep{tao2025mmsearch_plus}.
Extending open-web retrieval to video, VideoDR~\citep{liu2026watching_videodr} tests multi-frame anchor extraction while filtering unimodal shortcuts, VideoSearcher~\citep{gao2026videosearcher} unifies frame localization, region cropping, and multimodal search on VideoSearch-QA, and VideoGAIA~\citep{VideoGAIA} evaluates multi-hop video inspection and web browsing across tasks screened for tool necessity.
These offline search tasks provide the entire video at query time.
In \bench{}, models can inspect only what has already occurred. A model may have to recover an earlier cue or wait for a new one before it can formulate a useful search.

\section{The \bench{} Benchmark}
\label{sec:benchmark}

\begin{figure*}[t]
\centering
\includegraphics[width=0.9\linewidth]{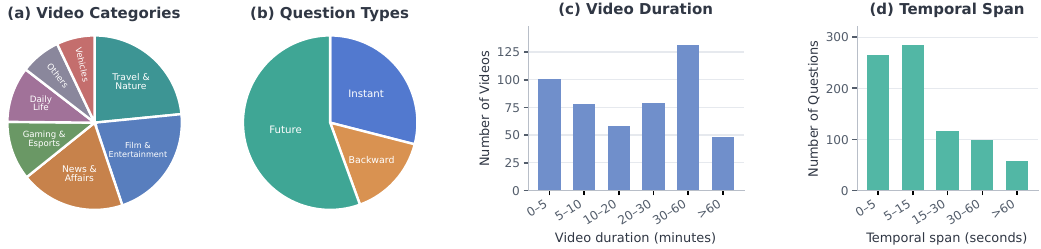}
\vspace{-3pt}
\caption{\textbf{Dataset overview of \bench{}.}
Panels (a) and (c) show the domains and durations of 495 videos, with sports, education, and science/technology grouped into \emph{Others}.
Panels (b) and (d) show the regimes and temporal spans of 821 questions.
We measure the span from the start of the earliest evidence to $t_q$ for Backward and Instant, and from $t_q$ to $t_{\mathrm{event}}$ for Future.}
\label{fig:dataset_stats}
\end{figure*}

\begin{figure*}[t]
\centering
\begin{subfigure}[b]{0.492\textwidth}
    \centering
    \includegraphics[width=\linewidth]{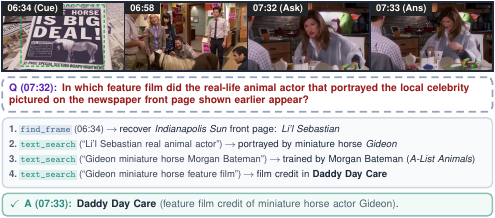}
    \vspace{-12pt}
    \caption{\textbf{Backward QA} ($t_{\mathrm{cue}} < t_q$).}
    \label{fig:qual_retrospective}
\end{subfigure}\hfill%
\begin{subfigure}[b]{0.492\textwidth}
    \centering
    \includegraphics[width=\linewidth]{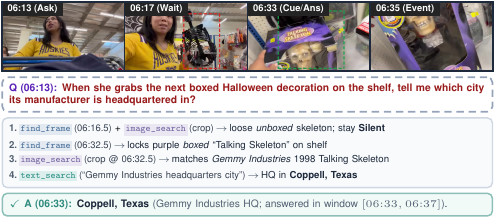}
    \vspace{-12pt}
    \caption{\textbf{Future QA} ($t_{\mathrm{event}} > t_q$).}
    \label{fig:qual_proactive}
\end{subfigure}
\vspace{-2pt}
\caption{\textbf{Representative multi-hop examples in \bench{}.}
(a) \textbf{Backward} ($58$\,s look-back, window $[07{:}32, 07{:}34]$): \texttt{find\_frame} recovers a vanished front-page clue, followed by multi-step \texttt{text\_search} to resolve the real-life horse actor's film credit.
(b) \textbf{Future} ($22$\,s wait, window $[06{:}33, 06{:}37]$): the agent stays silent past an unboxed distractor at $06{:}17$, then chains \texttt{find\_frame}, cropped \texttt{image\_search}, and \texttt{text\_search} on the target box.}
\label{fig:benchmark_examples}
\end{figure*}

\subsection{Task Formulation}
\label{sec:formulation}

In online video understanding~\citep{chen2024videollm,niu2025ovo,lu2026phostream}, an assistant receives a question at video time $t_q$ and can observe only the audiovisual stream up to the current time $t$.
It maintains a recent context window and dialogue state. With tools enabled, it can also revisit media in $[0,t]$ and search the web.
This cutoff applies to stream access. Web pages are available regardless of publication date, and the response windows use video timestamps independently of wall-clock inference time.
For each question, we record a reference answer, supporting URLs, a verification timestamp, and either evidence spans for Backward and Instant or a reference event time $t_{\mathrm{event}}>t_q$ for Future.
We withhold these annotations during autonomous evaluation.

Following prior work on shortcuts in multimodal search~\citep{tao2025mmsearch_plus,liu2026watching_videodr}, we apply four criteria to separate the cue identifying \emph{what to search} from the requested fact.
\begin{enumerate}[leftmargin=1.2em,itemsep=0.18em,topsep=0.2em]
    \item \textbf{Video insufficiency.} The target attribute or fact is not explicitly stated in the visual or audio stream.
    \item \textbf{Query insufficiency.} The question text omits unique entity identifiers that would bypass watching the stream.
    \item \textbf{Grounded reference.} Visual or speech cues in the stream disambiguate the intended entity or event.
    \item \textbf{Source support.} An inspectable external web source independently supports the reference answer.
\end{enumerate}
Models may still recover some answers from prior knowledge or residual wording cues. We therefore compare \emph{Direct Answer} and \emph{Zero-shot Agentic} runs in Sec.~\ref{sec:exp}.

\subsection{Temporal Regimes}
\label{sec:taxonomy}

\begin{figure*}[t]
\centering
\includegraphics[width=0.95\linewidth]{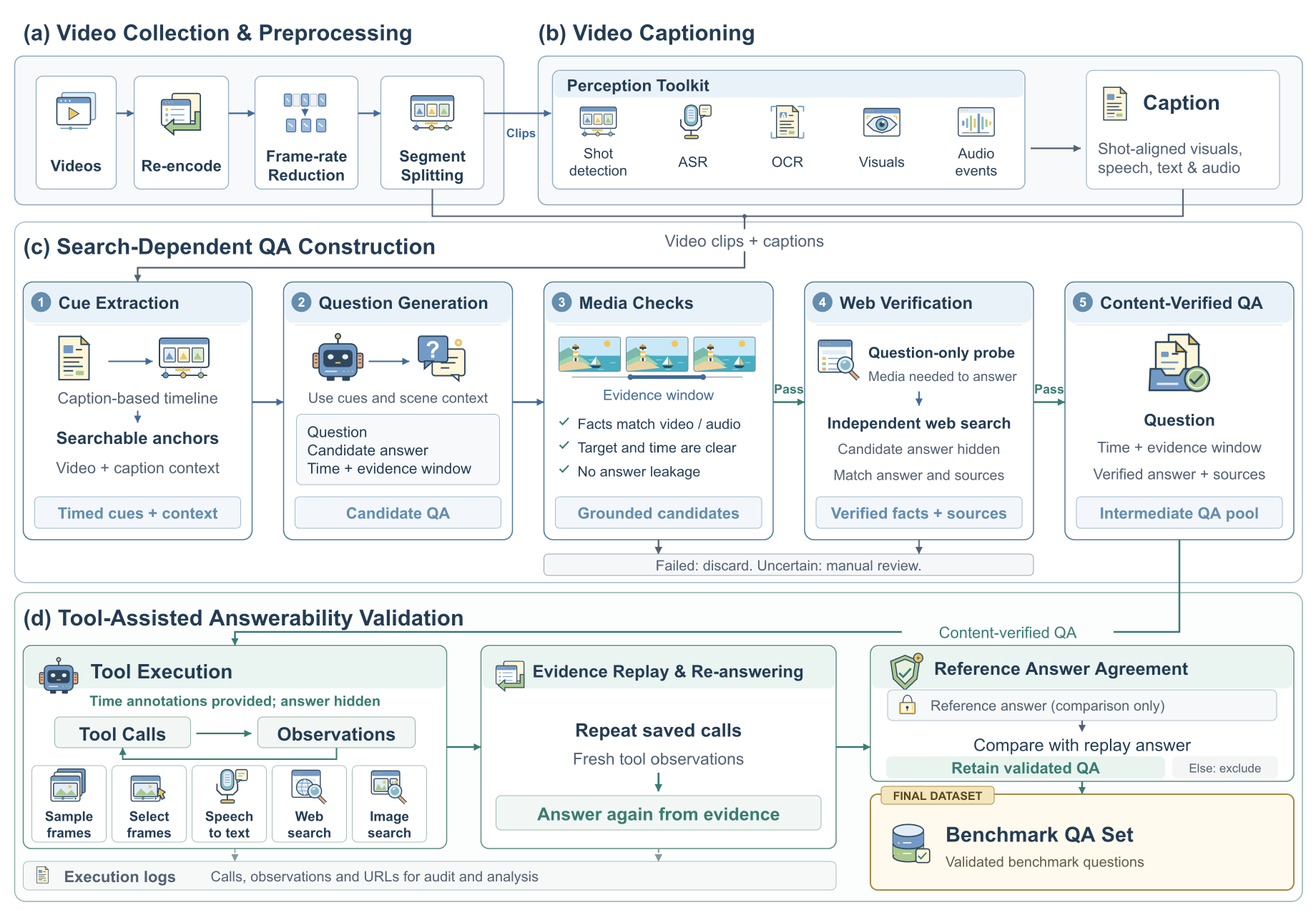}
\vspace{-6pt}
\caption{\textbf{Construction and verification pipeline of \bench{}.}
(a) We standardize videos and split them into clips.
(b) Gemini-2.5-Pro~\citep{comanici2025gemini} combines visual and audio annotations into shot-level captions.
(c) We screen candidate questions against the media and independent web evidence.
(d) We replay tool calls in a fresh session to check whether the results can be reproduced. The use of shortcut and answer-agreement checks varies across batches. A subsequent audit yields 821 questions.}
\label{fig:pipeline}
\end{figure*}

The visual or spoken cue identifying the target may occur at a different time from the question~\citep{niu2025ovo,wang2025proactivevideoqa,lu2026phostream}.
\bench{} groups questions by the timing of this cue ($t_{\mathrm{cue}}$) relative to $t_q$ (Fig.~\ref{fig:dataset_stats}b).

\paragraph{Backward ($t_{\mathrm{cue}} < t_q$).}
The question refers to one or more cues that appeared before $t_q$, including multi-span items that combine separate earlier observations (Fig.~\ref{fig:benchmark_examples}a).
When the cue falls outside the model's recent context, the assistant may need to revisit earlier frames or speech before querying the web.

\paragraph{Instant ($t_{\mathrm{cue}} \approx t_q$).}
The identifying visual or audio cue is observable near $t_q$.
The assistant must isolate the referent and retrieve the requested fact within the immediate response window.

\paragraph{Future ($t_{\mathrm{cue}} > t_q$).}
The question registers a standing request whose target entity or triggering event becomes identifiable only at a later stream timestamp $t_{\mathrm{event}}$ (Figs.~\ref{fig:teaser} and~\ref{fig:benchmark_examples}b).
The assistant must monitor the stream and respond near $t_{\mathrm{event}}$~\citep{wang2025proactivevideoqa,lu2026phostream}. Even a factually correct reply earns no credit if it falls outside the response window.

\subsection{Dataset Overview}
\label{sec:overview}

The 821 questions span 495 videos, of which 318 cover Travel \& Nature, Film \& Entertainment, or News \& Affairs (Fig.~\ref{fig:dataset_stats}a).
Stream duration averages 26.2\,min (median 21.0\,min, Fig.~\ref{fig:dataset_stats}c). We use the full duration for the 444 videos lasting at most 90\,min. For the 51 longer videos, we measure from the start of the first segment containing a retained question to the end of the last such segment.

\paragraph{Domain composition.}
The dataset contains 127 Backward (15.5\%), 238 Instant (29.0\%), and 456 Future questions (55.5\%).
The distribution varies by domain. Future accounts for 191 of 253 questions in Travel \& Nature, but only 6 of 99 in News \& Affairs. Travel \& Nature alone contributes 41.9\% of all Future questions.
Differences in scores across regimes may therefore reflect both temporal demands and domain composition.

\paragraph{Temporal horizons.}
Across all questions, the median temporal span is 10.0\,s and the 90th percentile is 54.0\,s (Fig.~\ref{fig:dataset_stats}d).
For \textbf{Short}, \textbf{Mid}, and \textbf{Long} horizons, we group Backward questions by look-back duration ($[0,30]$, $(30,60]$, and $>60$\,s) and Future questions by waiting time ($[0,15]$, $(15,30]$, and $>30$\,s). We assign one Backward question without formal span boundaries to the Long bin.

\subsection{Construction and Verification}
\label{sec:pipeline}
\label{sec:tools}

We use offline video analysis to propose questions and causal tool execution to test retrieval from the permitted observations and web sources (Fig.~\ref{fig:pipeline}).

\paragraph{(a) Video collection and preprocessing.}
We re-encode public YouTube videos, resample them at 2\,FPS, and split them into contiguous segments with MP4Box~\citep{gpac} while preserving their timestamps. We detect shot boundaries at the original frame rate and align them to the 2\,FPS timeline.

\paragraph{(b) Video captioning.}
We annotate visual content and on-screen text separately from speech, music, and sound effects. Gemini-2.5-Pro~\citep{comanici2025gemini} combines these observations into one caption per shot.
To check visual claims, we answer questions derived from draft captions directly from the video with the captions withheld and revise contradicted claims.
Captioning uses subtitles or automatic speech recognition (ASR). Evaluation transcripts are generated separately and expose only speech observed by time $t$.

\paragraph{(c) Search-dependent QA construction.}
Across four generation runs covering 15,774 captioned segments, Gemini models draft 66,184 questions with query times and evidence windows.
We check visual and spoken cues against the corresponding video and audio with the proposed answer withheld. We screen for facts already stated in the stream, ambiguous referents, and Future targets identifiable at $t_q$.
Initial review retains 43,732 questions. After verifying reference answers against web sources and checking referents and timing, 34,752 remain.

\paragraph{(d) Tool-assisted answerability validation.}
Some batches exclude questions answered correctly without tools, while others include additional candidates flagged for review. The 8,774 inputs to the tool stage therefore extend beyond the preceding pool and include skipped items.
In the four documented runs, Gemini-3.8-Flash~\citep{gemini38flash} plans calls without access to the reference answer or future media.
The executor provides \texttt{find\_frame} for past or current frames, \texttt{asr} for up to 30\,s of elapsed speech, \texttt{image\_search} for Google Lens search on an observed frame or crop, and \texttt{text\_search} for Google Search with Jina Reader page extraction and passage summaries.
Validation can also use annotated windows and an interval sampler (\texttt{sample\_frames}), both withheld from evaluated models.

In a fresh session, the executor repeats recorded calls and checks consistency with the original observations. Across the four runs, 6,792 candidates pass this replay check.
For some batches, we also compare an answer inferred from the replayed evidence alone with the reference. Agreement informs selection in those batches but is optional for inclusion.
We combine 1,817 selected questions with 459 earlier Backward and Instant questions. Of these 2,276, the 2,218 with successful execution replay proceed to the audit.

\paragraph{Post-verification audit.}
Repeated checks for ambiguous referents, unsupported links between cues and web evidence, premature disclosure of Future targets, and poor media quality leave 896 questions.
Human reviewers balance question density per video and remove subtitle shortcuts, retaining 826 questions.
A final manual check of answers and response windows excludes four items with entity or answer conflicts and one with insufficient temporal evidence. Reviewers also clarify the wording of 100 questions.
The final set contains 821 questions across 659 segments from 495 videos.

\paragraph{Scope of validation.}
Replay checks whether observations can be reproduced at verification time. Of the 821 retained questions, 134 have traces that fail a stricter test requiring answer agreement, source URLs, grounded retrieval, and a complete, valid output. These flags describe the original traces and predate manual revisions to the annotations.
We use traces solely for auditing. The choice of planner and the web results available at verification time may influence which questions enter the benchmark.

\section{Evaluation}
\label{sec:exp}
\label{sec:eval}

\begin{table*}[t]
\centering
\small
\caption{\textbf{Main results on \bench{}.}
Direct Answer disables external tools; Agentic Model (Zero-shot) enables tool calling.
Models are grouped into proprietary general MLLMs (\textit{Closed-source Models}), open-weight general MLLMs (\textit{Open-source Models}), and open-weight streaming-specialized systems (\textit{Streaming Models}).
\textbf{Params} reports parameter count (activated for MoE; ``---'' if undisclosed).
We report task means (Avg.) and temporal-horizon scores (Short, Mid, Long) on Backward (127 QA: 44/45/38 across $[0,30]$\,s, $(30,60]$\,s, $>60$\,s), Instant (238 QA), Future (456 QA: 316/87/53 across $[0,15]$\,s, $(15,30]$\,s, $>30$\,s), and sample-weighted \textbf{Overall} (821 QA).
Scores are on a 0--100 scale ($\uparrow$).
$\dagger$~Replays ground-truth event timestamps on Future (oracle trigger, not autonomous timing).
}
\label{tab:main_results_avg}
\setlength{\tabcolsep}{5.0pt}
\renewcommand{\arraystretch}{0.96}
\resizebox{0.9\textwidth}{!}{%
\begin{tabular}{@{}l|c|cccc|c|cccc|c@{}}
\toprule
\multirow{2}{*}{\textbf{Model}} & \multirow{2}{*}{\textbf{Params}} & \multicolumn{4}{c|}{\textbf{Backward}} & \multirow{2}{*}{\textbf{Instant}} & \multicolumn{4}{c|}{\textbf{Future}} & \multirow{2}{*}{\textbf{Overall}} \\
\cmidrule(lr){3-6}\cmidrule(lr){8-11}
 & & Avg. & Short & Mid & Long & & Avg. & Short & Mid & Long & \\
\midrule
\multicolumn{12}{c}{\textbf{Direct Answer}} \\
\midrule
\multicolumn{12}{l}{\textit{Closed-source Models}} \\
Gemini-3.8-Flash~\citep{gemini38flash} & --- & 33.23 & 50.00 & 32.89 & 14.21 & 36.97 & 19.47 & 26.27 & 5.75 & 1.51 & 26.67 \\
GPT-5.6-sol~\citep{openaigpt56} & --- & 62.05 & 54.09 & 80.00 & 50.00 & 58.91 & 41.62 & 44.37 & 30.80 & 43.02 & 49.79 \\
Doubao-Seed-2.0-Lite~\citep{seed2026seed2} & --- & 25.67 & 28.18 & 26.22 & 22.11 & 25.04 & 26.80 & 31.27 & 18.16 & 14.34 & 26.11 \\
\midrule
\multicolumn{12}{l}{\textit{Open-source Models}} \\
Qwen3.5-9B~\citep{qwen35blog} & 9B & 18.74 & 25.91 & 16.00 & 13.68 & 19.75 & 3.99 & 5.76 & 0.00 & 0.00 & 10.84 \\
Qwen3.5-27B~\citep{qwen35blog} & 27B & 27.40 & 32.73 & 23.56 & 25.79 & 26.13 & 14.30 & 17.91 & 8.05 & 3.02 & 19.76 \\
Qwen3.5-397B-A17B~\citep{qwen35blog} & 17B & 32.44 & 33.64 & 35.56 & 27.37 & 31.60 & 25.39 & 30.13 & 16.32 & 12.08 & 28.28 \\
Kimi-k3~\citep{team2026kimi} & --- & 46.30 & 45.45 & 55.11 & 36.84 & 50.17 & 33.73 & 39.81 & 25.06 & 11.70 & 40.44 \\
\midrule
\multicolumn{12}{l}{\textit{Streaming Models}} \\
MiniCPM-o~\citep{cui2026minicpm} & 9B & 26.46 & 31.82 & 19.56 & 28.42 & 24.71 & 7.76 & 6.71 & 8.97 & 12.08 & 15.57 \\
AURA~\citep{lu2026aura} & 8B & 27.09 & 32.27 & 21.78 & 27.37 & 25.13 & 19.82 & 21.33 & 17.70 & 14.34 & 22.48 \\
JoyAI-VL-Interaction~\citep{yao2026joyai} & 8B & 24.09 & 29.55 & 19.56 & 23.16 & 22.61 & 14.69 & 12.97 & 19.77 & 16.60 & 18.44 \\
MOSS-VL-Realtime~\citep{wang2026mossvl} & 11B & 22.52 & 21.36 & 21.78 & 24.74 & 21.34 & 29.56 & 28.67 & 31.72 & 31.32 & 26.09 \\
StreamForest$^{\dagger}$~\citep{zeng2025streamforest} & 7B & 23.46 & 22.27 & 20.44 & 28.42 & 23.78 & 26.58 & 26.27 & 28.74 & 24.91 & 25.29 \\
\midrule
\multicolumn{12}{c}{\textbf{Agentic Model (Zero-shot)}} \\
\midrule
\multicolumn{12}{l}{\textit{Closed-source Models}} \\
Gemini-3.8-Flash~\citep{gemini38flash} & --- & 66.46 & 62.73 & 84.00 & 50.00 & 67.82 & 28.20 & 32.97 & 16.09 & 19.62 & 45.60 \\
GPT-5.6-sol~\citep{openaigpt56} & --- & 68.66 & 54.55 & 95.11 & 53.68 & 71.43 & 52.76 & 54.37 & 46.67 & 53.21 & 60.63 \\
Doubao-Seed-2.0-Lite~\citep{seed2026seed2} & --- & 52.76 & 43.64 & 78.22 & 33.16 & 51.18 & 47.28 & 53.80 & 38.39 & 23.02 & 49.26 \\
\midrule
\multicolumn{12}{l}{\textit{Open-source Models}} \\
Qwen3.5-9B~\citep{qwen35blog} & 9B & 38.58 & 39.09 & 52.00 & 22.11 & 37.82 & 13.90 & 18.67 & 3.91 & 1.89 & 24.65 \\
Qwen3.5-27B~\citep{qwen35blog} & 27B & 49.76 & 40.00 & 72.00 & 34.74 & 49.75 & 41.67 & 47.22 & 26.44 & 33.58 & 45.26 \\
Qwen3.5-397B-A17B~\citep{qwen35blog} & 17B & 55.75 & 40.91 & 84.89 & 38.42 & 56.22 & 46.93 & 52.47 & 32.18 & 38.11 & 50.99 \\
Kimi-k3~\citep{team2026kimi} & --- & 60.94 & 49.55 & 82.22 & 48.95 & 61.43 & 46.71 & 53.29 & 36.09 & 24.91 & 53.18 \\
\midrule
\multicolumn{12}{l}{\textit{Streaming Models}} \\
JoyAI-VL-Interaction~\citep{yao2026joyai} & 8B & 24.09 & 29.09 & 20.89 & 22.11 & 21.34 & 31.58 & 28.80 & 42.07 & 30.94 & 27.45 \\
MOSS-VL-Realtime~\citep{wang2026mossvl} & 11B & 22.83 & 28.18 & 22.67 & 16.84 & 20.84 & 35.79 & 35.70 & 38.62 & 31.70 & 29.45 \\
\bottomrule
\end{tabular}%
}
\end{table*}

\subsection{Experimental Setup}
\label{sec:setup}

We evaluate 12 models in 21 zero-shot configurations on the same 821 questions (Tab.~\ref{tab:main_results_avg}).
The seven general-purpose MLLMs comprise Gemini-3.8-Flash~\citep{gemini38flash}, GPT-5.6-sol~\citep{openaigpt56}, Doubao-Seed-2.0-Lite~\citep{seed2026seed2}, Qwen3.5 (9B, 27B, and 397B-A17B)~\citep{qwen35blog}, and Kimi-k3~\citep{team2026kimi}.
The five streaming systems are MiniCPM-o~\citep{cui2026minicpm}, AURA~\citep{lu2026aura}, JoyAI-VL-Interaction~\citep{yao2026joyai}, MOSS-VL-Realtime~\citep{wang2026mossvl}, and StreamForest~\citep{zeng2025streamforest}.

\paragraph{Tool access.}
All 12 models run in \emph{Direct Answer} mode with external tools disabled.
For the seven general-purpose models, JoyAI-VL-Interaction, and MOSS-VL-Realtime, we also append instructions for the causal tools in Sec.~\ref{sec:tools} and allow up to ten tool-calling turns (\emph{Zero-shot Agentic}).
These nine pairs measure the joint effect of the tool prompt and tool access.
General-purpose models share a base prompt, while streaming models retain their native system prompts.

\paragraph{Stream access.}
General-purpose models receive a 60\,s visual window sampled at 1\,FPS and speech transcripts up to the current video time $t$.
Streaming systems retain their native frame sampling and memory policies and receive native audio or streamed transcripts.
No main run calls \texttt{asr} separately.
All models determine when to answer Future questions autonomously except StreamForest, which receives the reference event time and serves as an oracle-timed baseline.
The shared response windows measure timing in video time.
Inference costs and wall-clock latency can vary across models.

\paragraph{Item alignment.}
We matched all 21 runs by source identifier and verified item identity.
For 100 questions reworded during review, Qwen3.5-27B and Qwen3.5-397B-A17B used the revised wording.
Earlier runs retain the scores obtained with the original wording.
This difference limits exact comparisons across models.

\begin{figure*}[t]
\centering
\includegraphics[width=\textwidth]{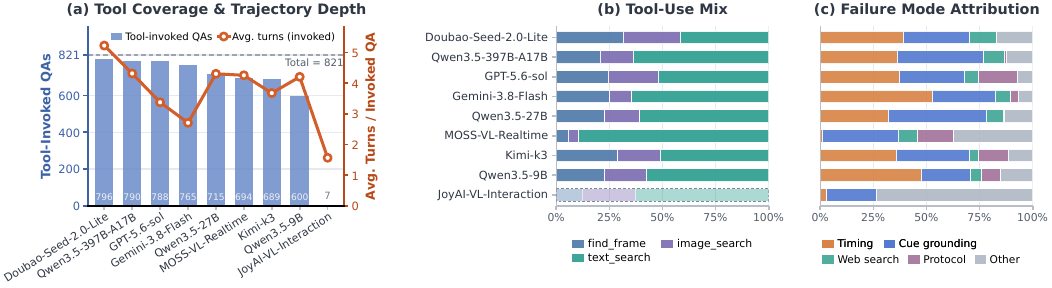}
\vspace{-6pt}
\caption{\textbf{Tool use and failure analysis across nine Agentic runs.}
(a) Bars count questions with at least one executed tool call out of 821. The line shows mean tool-calling turns on these questions, counting parallel calls in one turn once.
(b) Tool shares count each tool at most once per question. No run invokes standalone \texttt{asr}. Dashed marks indicate JoyAI-VL-Interaction, which uses tools on only 7 questions.
(c) Automated attribution assigns one primary cause to each score below 100. \emph{Other} includes unanswered questions, unrecognized cues, partial answers, and runtime errors.
}
\label{fig:tool_invocation}
\end{figure*}

\subsection{Evaluation Metrics}
\label{sec:metrics}

We discard empty outputs, silence markers, and acknowledgements.
A formal answer must fall within $[t_q,t_q+2\mathrm{s}]$ for Backward and Instant or within $[t_{\mathrm{event}}-2\mathrm{s},t_{\mathrm{event}}+2\mathrm{s}]$ for Future, including both endpoints.
GPT-5.5~\citep{openaigpt55} grades eligible answers against the reference on a 0--5 scale~\citep{zheng2023judging,chen2024mllm}.
The rubric awards 5 for a complete answer, 4 for minor imprecision, 3 for a partially correct answer, 2 for a related answer missing the central fact, 1 for an incorrect guess, and 0 for an unrelated or unusable reply.
We multiply the grade by 20.
Missing answers, out-of-window replies, and inference or protocol failures receive zero.
We average over all questions in each regime or horizon, including failures.
\textbf{Overall} averages over all 821 questions, giving Future a weight of $456/821$.

\paragraph{Separating timing from content.}
For Future, let $C$ be the fraction of questions with an in-window answer and $\bar{s}_{\mathrm{in}}$ the mean score on those questions.
An in-window answer takes precedence over earlier speech and counts toward coverage even if its content earns zero.
All other questions contribute zero, so
\begin{equation}
    \mathrm{Future\ Avg.} = C\,\bar{s}_{\mathrm{in}}.
    \label{eq:future_coverage}
\end{equation}
The conditional mean describes the questions a model answered in time, which can differ across models.

\subsection{Main Results}
\label{sec:main_results}
\label{sec:temporal_analysis}

\paragraph{Overall performance.}
All nine paired models score higher in Agentic mode, with a mean gain of $15.56$ points across pairs (Tab.~\ref{tab:main_results_avg}).
GPT-5.6-sol leads both settings ($49.79$ Direct and $60.63$ Agentic).
Among open-weight models, Kimi-k3 scores highest ($53.18$ Agentic).
Within Qwen3.5, Agentic scores increase from $24.65$ at 9B to $45.26$ at 27B and $50.99$ at 397B-A17B.

\begin{figure}[!t]
\centering
\includegraphics[width=\columnwidth]{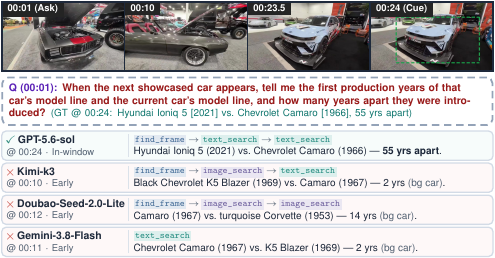}
\vspace{-4pt}
\caption{\textbf{Qualitative comparison on a Mid-horizon Future episode} ($t_q\!=\!00{:}01$, $t_{\mathrm{event}}\!=\!00{:}24$; $23$\,s wait, window $[00{:}22, 00{:}26]$).
Consistent with the \textbf{Short}$\to$\textbf{Mid} Future drop in Tab.~\ref{tab:main_results_avg}, background exhibition vehicles during $00{:}10$--$00{:}12$ lure Kimi-k3, Doubao-Seed-2.0-Lite, and Gemini-3.8-Flash into premature answers ($0$\,pt), whereas GPT-5.6-sol waits for the Hyundai Ioniq~5~N at $00{:}24$ and verifies both debut years ($100$\,pt).}
\label{fig:tool_error_diagnostics}
\end{figure}

\paragraph{Temporal horizons.}
All seven general-purpose models improve in every regime with tool access, yet Future remains their lowest-scoring regime in Agentic mode.
Their Backward scores peak at Mid horizons and fall for look-backs beyond 60\,s.
On Future, all seven score lower on Mid than on Short waits.
For instance, the early response rate of Agentic Qwen3.5-27B rises from $29.75\%$ to $60.92\%$, and its score falls from $47.22$ to $26.44$.
Four models recover some of this loss on Long waits.
The bins contain different questions, so these differences cannot be attributed to wait duration alone.

\paragraph{In-window coverage and answer quality.}
Agentic GPT-5.6-sol scores $85.93$ on its 280 in-window answers, but answers early on $30.48\%$ of the 456 Future questions.
Its Future average is therefore $52.76$ at $61.40\%$ coverage (Eq.~\ref{eq:future_coverage}).
The two paired streaming systems show larger gains on Future than on Backward or Instant, but for different reasons.
With the tool prompt, JoyAI-VL-Interaction answers in time on $76.97\%$ of Future questions, up from $32.24\%$, while its conditional mean falls from $45.58$ to $41.03$.
Its Future score rises from $14.69$ to $31.58$ despite executing tools on only seven of the 821 questions.
For MOSS-VL-Realtime, coverage falls from $83.11\%$ to $65.13\%$, but the conditional mean rises from $35.57$ to $54.95$, raising its Future score from $29.56$ to $35.79$.

\paragraph{Tool use and failures.}
More tool turns do not consistently predict higher scores (Fig.~\ref{fig:tool_invocation}a,b).
Among questions with at least one executed tool call, Doubao-Seed-2.0-Lite averages $5.23$ turns, compared with $3.38$ for GPT-5.6-sol and $3.68$ for Kimi-k3.
General-purpose models combine text search with frame inspection and reverse image search, while text search accounts for $89.3\%$ of MOSS-VL-Realtime's recorded tool usage.
Among episodes scoring below 100, automated attribution assigns $32.1\%$--$52.7\%$ of general-purpose models' errors to timing and $23.2\%$--$46.2\%$ to cue grounding (Fig.~\ref{fig:tool_invocation}c).
For the two streaming systems, at most $3.1\%$ fall into the timing category.
The classifier groups unanswered questions and runtime failures under \emph{Other}, so this low share can coexist with frequent missed windows.

\paragraph{When tool instructions hurt.}
In a separate control on all 821 questions, we append instructions for frame inspection, image search, and text search to MiniCPM-o's native prompt.
Overall falls from $15.57$ to $10.38$ and Future from $7.76$ to $1.89$.
On 425 of the 456 Future questions the model remains silent through the response window without calling a tool.

\paragraph{Premature triggering.}
In Fig.~\ref{fig:tool_error_diagnostics}, three models answer as background cars pass through the frame, before the next featured vehicle appears.
GPT-5.6-sol waits until the Hyundai Ioniq~5~N appears, then verifies its debut year and that of the Chevrolet Camaro.

\subsection{Controlled Ablations}
\label{sec:controlled_studies}

We sample 168 source videos with seed 42 and retain all 270 associated questions (42 Backward, 78 Instant, 150 Future), with 38--39 questions per domain.
We use Qwen3.5-27B with thinking enabled, temperature $0.6$, top-$p$ $0.95$, a limit of $32{,}768$ output tokens, and a 60\,s visual window unless otherwise specified.
Each decision starts from the observed stream without a dialogue history of prior silent steps.
We allow up to four stream-inspection calls and four web searches per question, with separate budgets.
The sample and interaction protocol differ from those in Tab.~\ref{tab:main_results_avg}, so we compare conditions within each ablation.

\begin{table}[!t]
\centering
\small
\caption{\textbf{Future timing and grounding for Qwen3.5-27B.}
Single-turn decisions use 60\,s at 2\,FPS and up to four calls per tool group.
\textbf{Score} averages all 150 questions (0--100).
\textbf{Valid Score} averages in-window replies for Autonomous and replies at $t_{\mathrm{event}}$ for oracle runs.
\textbf{Valid} and \textbf{Err.} give valid reply and failure rates (\%).
The anchor identifies the target without revealing the answer.
$^{\dagger}$API/JSON errors ($6.67\%$) and unfinished retries ($4.00\%$) score zero.}
\label{tab:ablation_future_control}
\begingroup
\setlength{\tabcolsep}{4.8pt}
\renewcommand{\arraystretch}{1.02}
\resizebox{\columnwidth}{!}{%
\begin{tabular}{@{}l|rr|rr@{}}
\toprule
\textbf{Condition} & \textbf{Score} & \textbf{Valid Score} & \textbf{Valid (\%)} & \textbf{Err. (\%)} \\
\midrule
Autonomous                    & 11.87 & 68.46 & 17.33 & 10.67$^{\dagger}$ \\
\quad + Oracle trigger        & 84.93 & 86.08 & 98.67 & 1.33\phantom{$^{\dagger}$} \\
\quad + Trigger + anchor      & 93.87 & 95.14 & 98.67 & 1.33\phantom{$^{\dagger}$} \\
\bottomrule
\end{tabular}%
}
\endgroup
\end{table}

\paragraph{When to answer.}
On the 150 Future questions (98 Short, 28 Mid, 24 Long), the autonomous model makes a fresh decision at each step from $t_q$ until its first formal reply (Tab.~\ref{tab:ablation_future_control}).
It answers 108 questions early and 26 in time, with 16 failed or unfinished episodes.
All 26 timely replies occur on Short waits.
Their mean score of $68.46$ translates to just $11.87$ across all 150 questions.
Forcing a reply at $t_{\mathrm{event}}$ raises the score to $84.93$, with 148 valid replies.
Providing an additional cue identifying the target without disclosing the requested fact raises it to $93.87$ at the same response rate.
The larger gain comes from supplying the trigger time, although this intervention also reduces the number of failed episodes.

\begin{table}[!t]
\centering
\small
\caption{\textbf{Stream access and tools for Qwen3.5-27B.}
Scores (0--100) cover 42 Backward, 78 Instant, and 150 Future questions. Overall averages all 270 scores.
\textbf{Str.} indicates stream input and \textbf{Loc.} enables frame and speech inspection.
\texttt{V} excludes speech from both.
\textbf{Web} enables text search (\texttt{Txt}) or text and image search (\texttt{T+I}).
$^{\dagger}$Single-turn scoring without Future timing.}
\label{tab:ablation_information}
\begingroup
\setlength{\tabcolsep}{3.6pt}
\renewcommand{\arraystretch}{1.01}
\resizebox{\columnwidth}{!}{%
\begin{tabular}{@{}lccc|ccc|c@{}}
\toprule
\textbf{Setting} & \textbf{Str.} & \textbf{Loc.} & \textbf{Web} & \textbf{Back.} & \textbf{Inst.} & \textbf{Fut.} & \textbf{Overall} \\
\midrule
Query only$^{\dagger}$  & \xmark & \xmark & --- & 11.90 & 12.31 &  0.00 &  5.41 \\
Query + Web$^{\dagger}$ & \xmark & \xmark & Txt & 27.62 & 21.03 &  0.00 & 10.37 \\
\midrule
Direct (no tools)       & \cmark & \xmark & --- & 28.57 & 30.26 & 30.67 & 30.22 \\
Locate only             & \cmark & \cmark & --- & 36.67 & 25.90 & 39.47 & 35.11 \\
Text Web only           & \cmark & \xmark & Txt & 61.43 & 55.13 & 40.93 & 48.22 \\
Multimodal Web          & \cmark & \xmark & T+I & 61.43 & 52.31 & 49.33 & 52.07 \\
Full Agent (w/o ASR)    & V      & \cmark & T+I & 47.14 & 48.46 & 48.80 & 48.44 \\
\textbf{Full Agent}     & \cmark & \cmark & T+I & 62.38 & 62.31 & 44.53 & 52.44 \\
\bottomrule
\end{tabular}%
}
\endgroup
\end{table}

\paragraph{What to search.}
Tab.~\ref{tab:ablation_information} varies stream access and retrieval tools at 1\,FPS.
Without the stream, the model scores $5.41$ Overall given only the question and $10.37$ with text search.
Both controls score zero on Future even when we waive the timing requirement.
With the stream, the model scores $30.22$ without tools, $35.11$ with stream inspection alone, and $48.22$ with text search alone.
Adding reverse image search to text search raises Future from $40.93$ to $49.33$.

\paragraph{Which cues help.}
Adding stream inspection to multimodal web search changes Overall only slightly ($52.07$ to $52.44$).
This average masks a gain on Instant ($52.31$ to $62.31$) and a decline on Future ($49.33$ to $44.53$).
Removing speech from the full agent also has different effects across regimes.
Backward and Instant fall by $15.24$ and $13.85$ points, respectively, while Future rises by $4.27$ points.

\paragraph{Observation budget and thinking mode.}
We vary one setting at a time for the full agent on the same 270 questions.
At 1\,FPS, extending the visual window from 30 to 120\,s raises Backward from $39.05$ to $70.00$, while Future changes from $45.87$ to $44.93$.
At 60\,s, increasing the sampling rate from 1 to 2\,FPS lowers Overall from $52.44$ to $50.15$.
Disabling thinking at 1\,FPS lowers Overall to $37.70$.
These comparisons measure score changes under each setting without controlling for inference cost.

\section{Conclusion}
\label{sec:conclusion}

\bench{} evaluates whether a streaming assistant can identify a search target from observed video and speech, retrieve an external fact, and answer at the right time.
Across nine paired models, the agentic setting raises Overall by 15.56 points on average.
The Future results show why a single score can obscure important differences. JoyAI-VL-Interaction answers more often within the window, while MOSS-VL-Realtime answers fewer questions in time but earns more credit on those answers.
In the controlled Qwen3.5-27B study, supplying the event time yields a larger gain than subsequently supplying the identifying cue.
Together, these findings motivate evaluating response timing alongside the quality of retrieval and answer generation.

\paragraph{Limitations.}
\label{sec:limits}
The benchmark reflects the domains, verification tools, and web sources used during construction. Prior knowledge can resolve some questions without search, and live web results can change.
The main comparisons preserve native streaming configurations, and some runs used earlier question wording.
Video-time scoring measures when the model responds in the stream. It leaves wall-clock latency, inference cost, and the faithfulness of supporting citations unmeasured.

{
    \small
    \bibliographystyle{ieeenat_fullname}
    \bibliography{main}

\begin{thebibliography}{83}
\providecommand{\natexlab}[1]{#1}
\providecommand{\url}[1]{\texttt{#1}}
\expandafter\ifx\csname urlstyle\endcsname\relax
  \providecommand{\doi}[1]{doi: #1}\else
  \providecommand{\doi}{doi: \begingroup \urlstyle{rm}\Url}\fi

\bibitem[{Anthropic}(2026)]{claudeopus48}
{Anthropic}.
\newblock Claude opus 4.8 system card.
\newblock \url{https://www-cdn.anthropic.com/0b4915911bb0d19eca5b5ee635c80fef830a37ea.pdf}, 2026.

\bibitem[Bai et~al.(2025{\natexlab{a}})Bai, Cai, Chen, Chen, Chen, Cheng, Deng, Ding, Gao, Ge, Ge, Guo, Huang, Huang, Huang, Hui, Jiang, Li, Li, Li, Li, Lin, Lin, Liu, Liu, Liu, Liu, Liu, Liu, Lu, Luo, Lv, Men, Meng, Ren, Ren, Song, Sun, Tang, Tu, Wan, Wang, Wang, Wang, Wang, Xie, Xu, Xu, Xu, Yang, Yang, Yang, Yang, Yu, Zhang, Zhang, Zhang, Zheng, Zhong, Zhou, Zhou, Zhou, Zhu, and Zhu]{Qwen3-VL}
Shuai Bai, Yuxuan Cai, Ruizhe Chen, Keqin Chen, Xionghui Chen, Zesen Cheng, Lianghao Deng, Wei Ding, Chang Gao, Chunjiang Ge, Wenbin Ge, Zhifang Guo, Qidong Huang, Jie Huang, Fei Huang, Binyuan Hui, Shutong Jiang, Zhaohai Li, Mingsheng Li, Mei Li, Kaixin Li, Zicheng Lin, Junyang Lin, Xuejing Liu, Jiawei Liu, Chenglong Liu, Yang Liu, Dayiheng Liu, Shixuan Liu, Dunjie Lu, Ruilin Luo, Chenxu Lv, Rui Men, Lingchen Meng, Xuancheng Ren, Xingzhang Ren, Sibo Song, Yuchong Sun, Jun Tang, Jianhong Tu, Jianqiang Wan, Peng Wang, Pengfei Wang, Qiuyue Wang, Yuxuan Wang, Tianbao Xie, Yiheng Xu, Haiyang Xu, Jin Xu, Zhibo Yang, Mingkun Yang, Jianxin Yang, An Yang, Bowen Yu, Fei Zhang, Hang Zhang, Xi Zhang, Bo Zheng, Humen Zhong, Jingren Zhou, Fan Zhou, Jing Zhou, Yuanzhi Zhu, and Ke Zhu.
\newblock Qwen3-vl technical report.
\newblock \emph{arXiv preprint arXiv:2511.21631}, 2025{\natexlab{a}}.

\bibitem[Bai et~al.(2025{\natexlab{b}})Bai, Chen, Liu, Wang, Ge, Song, Dang, Wang, Wang, Tang, Zhong, Zhu, Yang, Li, Wan, Wang, Ding, Fu, Xu, Ye, Zhang, Xie, Cheng, Zhang, Yang, Xu, and Lin]{Qwen2.5-VL}
Shuai Bai, Keqin Chen, Xuejing Liu, Jialin Wang, Wenbin Ge, Sibo Song, Kai Dang, Peng Wang, Shijie Wang, Jun Tang, Humen Zhong, Yuanzhi Zhu, Mingkun Yang, Zhaohai Li, Jianqiang Wan, Pengfei Wang, Wei Ding, Zheren Fu, Yiheng Xu, Jiabo Ye, Xi Zhang, Tianbao Xie, Zesen Cheng, Hang Zhang, Zhibo Yang, Haiyang Xu, and Junyang Lin.
\newblock Qwen2.5-vl technical report.
\newblock \emph{arXiv preprint arXiv:2502.13923}, 2025{\natexlab{b}}.

\bibitem[Bhattacharyya et~al.(2025)Bhattacharyya, Xu, Haresh, Pourreza, Liu, Panchal, Sigal, and Memisevic]{livecook_nips25}
Apratim Bhattacharyya, Bicheng Xu, Sanjay Haresh, Reza Pourreza, Litian Liu, Sunny Panchal, Leonid Sigal, and Roland Memisevic.
\newblock Can multi-modal {LLM}s provide live step-by-step task guidance?
\newblock In \emph{NeurIPS}, 2025.

\bibitem[{ByteDance}(2025)]{seed2025vision}
{ByteDance}.
\newblock Doubao-seed-1.6.
\newblock Available at \href{https://console.volcengine.com/ark/region:ark+cn-beijing/model/detail?Id=doubao-seed-1-6}{Volcengine ARK Platform}, 2025.

\bibitem[{ByteDance}(2026)]{seed2026vision}
{ByteDance}.
\newblock Doubao-seed-1.8.
\newblock Available at \href{https://console.volcengine.com/ark/region:ark+cn-beijing/model/detail?Id=doubao-seed-1-8}{Volcengine ARK Platform}, 2026.

\bibitem[Chen et~al.(2024{\natexlab{a}})Chen, Chen, Zhang, Wang, Liu, Zhou, Zhang, Wan, Zhou, and Sun]{chen2024mllm}
Dongping Chen, Ruoxi Chen, Shilin Zhang, Yaochen Wang, Yinuo Liu, Huichi Zhou, Qihui Zhang, Yao Wan, Pan Zhou, and Lichao Sun.
\newblock Mllm-as-a-judge: Assessing multimodal llm-as-a-judge with vision-language benchmark.
\newblock In \emph{ICML}, 2024{\natexlab{a}}.

\bibitem[Chen et~al.(2024{\natexlab{b}})Chen, Lv, Wu, Lin, Song, Gao, Liu, Gao, Mao, and Shou]{chen2024videollm}
Joya Chen, Zhaoyang Lv, Shiwei Wu, Kevin~Qinghong Lin, Chenan Song, Difei Gao, Jia-Wei Liu, Ziteng Gao, Dongxing Mao, and Mike~Zheng Shou.
\newblock Videollm-online: Online video large language model for streaming video.
\newblock In \emph{CVPR}, pages 18407--18418, 2024{\natexlab{b}}.

\bibitem[Chen et~al.(2026)Chen, Feng, Chen, Huang, Dai, Shou, Lin, Yue, Gao, and Pang]{chen2026opensearch}
Shuang Chen, Kaituo Feng, Hangting Chen, Wenxuan Huang, Dasen Dai, Quanxin Shou, Yunlong Lin, Xiangyu Yue, Shenghua Gao, and Tianyu Pang.
\newblock Opensearch-vl: An open recipe for frontier multimodal search agents.
\newblock \emph{arXiv preprint arXiv:2605.05185}, 2026.

\bibitem[Comanici et~al.(2025)Comanici, Bieber, Schaekermann, Pasupat, Sachdeva, Dhillon, Blistein, Ram, Zhang, Rosen, et~al.]{comanici2025gemini}
Gheorghe Comanici, Eric Bieber, Mike Schaekermann, Ice Pasupat, Noveen Sachdeva, Inderjit Dhillon, Marcel Blistein, Ori Ram, Dan Zhang, Evan Rosen, et~al.
\newblock Gemini 2.5: Pushing the frontier with advanced reasoning, multimodality, long context, and next generation agentic capabilities.
\newblock \emph{arXiv preprint arXiv:2507.06261}, 2025.

\bibitem[Cui et~al.(2026)Cui, Xu, Wang, Yu, Sun, Xu, Wang, He, Ma, Cai, et~al.]{cui2026minicpm}
Junbo Cui, Bokai Xu, Chongyi Wang, Tianyu Yu, Weiyue Sun, Yingjing Xu, Tianran Wang, Zhihui He, Wenshuo Ma, Tianchi Cai, et~al.
\newblock Minicpm-o 4.5: Towards real-time full-duplex omni-modal interaction.
\newblock \emph{arXiv preprint arXiv:2604.27393}, 2026.

\bibitem[Ding et~al.(2025)Ding, Wu, Yang, Jiang, Zhang, Bai, Chen, and Cao]{ding2025streammind}
Xin Ding, Hao Wu, Yifan Yang, Shiqi Jiang, Qianxi Zhang, Donglin Bai, Zhibo Chen, and Ting Cao.
\newblock Streammind: Unlocking full frame rate streaming video dialogue through event-gated cognition.
\newblock In \emph{ICCV}, pages 13448--13459, 2025.

\bibitem[Fu et~al.(2025)Fu, Dai, Luo, Li, Ren, Zhang, Wang, Zhou, Shen, Zhang, et~al.]{fu2025video}
Chaoyou Fu, Yuhan Dai, Yongdong Luo, Lei Li, Shuhuai Ren, Renrui Zhang, Zihan Wang, Chenyu Zhou, Yunhang Shen, Mengdan Zhang, et~al.
\newblock Video-mme: The first-ever comprehensive evaluation benchmark of multi-modal llms in video analysis.
\newblock In \emph{CVPR}, pages 24108--24118, 2025.

\bibitem[Fu et~al.(2024)Fu, Yang, Kuang, Song, Li, Zhu, Luo, Wang, Lu, Huang, Li, Tang, Shan, Lin, Liu, Wu, Feng, Liu, Huang, Tang, Chen, Jin, Liu, and Bai]{fu2024ocrbenchv2improvedbenchmark}
Ling Fu, Biao Yang, Zhebin Kuang, Jiajun Song, Yuzhe Li, Linghao Zhu, Qidi Luo, Xinyu Wang, Hao Lu, Mingxin Huang, Zhang Li, Guozhi Tang, Bin Shan, Chunhui Lin, Qi Liu, Binghong Wu, Hao Feng, Hao Liu, Can Huang, Jingqun Tang, Wei Chen, Lianwen Jin, Yuliang Liu, and Xiang Bai.
\newblock Ocrbench v2: An improved benchmark for evaluating large multimodal models on visual text localization and reasoning, 2024.

\bibitem[Gao et~al.(2026)Gao, Bao, Peng, Li, Huang, Liu, Li, Gan, Hu, Xie, et~al.]{gao2026videosearcher}
Zhenkun Gao, Yicheng Bao, Jinlong Peng, Xueheng Li, Theo Huang, Bangwei Liu, Kunquan Li, Zhenye Gan, Tao Hu, Chengjun Xie, et~al.
\newblock Videosearcher: Empowering video deep research with multi-tool agentic reasoning via reinforcement learning.
\newblock \emph{arXiv preprint arXiv:2607.02927}, 2026.

\bibitem[Geng et~al.(2025)Geng, Xia, Zhang, Wang, Wang, Ding, Wang, Wu, Zhao, Li, et~al.]{geng2025webwatcher}
Xinyu Geng, Peng Xia, Zhen Zhang, Xinyu Wang, Qiuchen Wang, Ruixue Ding, Chenxi Wang, Jialong Wu, Yida Zhao, Kuan Li, et~al.
\newblock Webwatcher: Breaking new frontiers of vision-language deep research agent.
\newblock \emph{arXiv preprint arXiv:2508.05748}, 2025.

\bibitem[{Google DeepMind}(2025)]{gemini3pro2025}
{Google DeepMind}.
\newblock Gemini 3 pro model card.
\newblock Available at \href{https://storage.googleapis.com/deepmind-media/Model-Cards/Gemini-3-Pro-Model-Card.pdf}{Google DeepMind Model Cards}, 2025.

\bibitem[{Google DeepMind}(2026{\natexlab{a}})]{gemini3.1pro2025}
{Google DeepMind}.
\newblock Gemini 3.1 pro model card.
\newblock Available at \href{https://storage.googleapis.com/deepmind-media/Model-Cards/Gemini-3-1-Pro-Model-Card.pdf}{Google DeepMind Model Cards}, 2026{\natexlab{a}}.

\bibitem[{Google DeepMind}(2026{\natexlab{b}})]{gemini35flash}
{Google DeepMind}.
\newblock Gemini 3.5 flash model card.
\newblock \url{https://storage.googleapis.com/deepmind-media/Model-Cards/Gemini-3-5-Flash-Model-Card.pdf}, 2026{\natexlab{b}}.

\bibitem[{Google DeepMind}(2026{\natexlab{c}})]{gemini38flash}
{Google DeepMind}.
\newblock Gemini 3.8 flash model card.
\newblock \url{https://storage.googleapis.com/deepmind-media/Model-Cards/Gemini-3-8-Flash-Model-Card.pdf}, 2026{\natexlab{c}}.

\bibitem[{GPAC Team}(2024)]{gpac}
{GPAC Team}.
\newblock Gpac ultramedia oss for video streaming \& next-gen multimedia transcoding, packaging \& delivery, 2024.

\bibitem[Hong et~al.(2025)Hong, Zhao, Zhu, Lu, Xu, and Yu]{hong2025deepeyesv2}
Jack Hong, Chenxiao Zhao, ChengLin Zhu, Weiheng Lu, Guohai Xu, and Xing Yu.
\newblock Deepeyesv2: Toward agentic multimodal model.
\newblock \emph{arXiv preprint arXiv:2511.05271}, 2025.

\bibitem[Huang et~al.(2026)Huang, Zeng, Wang, Fang, Cao, Chu, Yin, Chen, Yin, Chen, et~al.]{huang2026visiondeepresearch}
Wenxuan Huang, Yu Zeng, Qiuchen Wang, Zhen Fang, Shaosheng Cao, Zheng Chu, Qingyu Yin, Shuang Chen, Zhenfei Yin, Lin Chen, et~al.
\newblock Vision-deepresearch: Incentivizing deepresearch capability in multimodal large language models.
\newblock \emph{arXiv preprint arXiv:2601.22060}, 2026.

\bibitem[Huang et~al.(2025)Huang, Li, Li, Wang, Zeng, Liang, Wu, Chen, Li, and Wang]{huang2025online}
Zhenpeng Huang, Xinhao Li, Jiaqi Li, Jing Wang, Xiangyu Zeng, Cheng Liang, Tao Wu, Xi Chen, Liang Li, and Limin Wang.
\newblock {Online Video Understanding: OVBench and VideoChat-Online}.
\newblock In \emph{CVPR}, 2025.

\bibitem[Hurst et~al.(2024)Hurst, Lerer, Goucher, Perelman, Ramesh, Clark, Ostrow, Welihinda, Hayes, Radford, et~al.]{hurst2024gpt}
Aaron Hurst, Adam Lerer, Adam~P Goucher, Adam Perelman, Aditya Ramesh, Aidan Clark, AJ Ostrow, Akila Welihinda, Alan Hayes, Alec Radford, et~al.
\newblock Gpt-4o system card.
\newblock \emph{arXiv preprint arXiv:2410.21276}, 2024.

\bibitem[Jiang et~al.(2024)Jiang, Zhang, Guo, Wu, Lei, Qiu, Lu, Chen, Song, Gao, et~al.]{jiang2024mmsearch}
Dongzhi Jiang, Renrui Zhang, Ziyu Guo, Yanmin Wu, Jiayi Lei, Pengshuo Qiu, Pan Lu, Zehui Chen, Guanglu Song, Peng Gao, et~al.
\newblock Mmsearch: Benchmarking the potential of large models as multi-modal search engines.
\newblock \emph{arXiv preprint arXiv:2409.12959}, 2024.

\bibitem[Li et~al.(2023)Li, Wang, He, Li, Wang, Liu, Wang, Xu, Chen, Luo, Wang, and Qiao]{Li2023MVBenchAC}
Kunchang Li, Yali Wang, Yinan He, Yizhuo Li, Yi Wang, Yi Liu, Zun Wang, Jilan Xu, Guo Chen, Ping Luo, Limin Wang, and Yu Qiao.
\newblock Mvbench: A comprehensive multi-modal video understanding benchmark.
\newblock \emph{2024 IEEE/CVF Conference on Computer Vision and Pattern Recognition (CVPR)}, pages 22195--22206, 2023.

\bibitem[Li et~al.(2025)Li, Hu, Shao, Shen, and Nie]{li2025lion}
Wei Li, Bing Hu, Rui Shao, Leyang Shen, and Liqiang Nie.
\newblock Lion-fs: Fast \& slow video-language thinker as online video assistant.
\newblock In \emph{2025 IEEE/CVF Conference on Computer Vision and Pattern Recognition (CVPR)}, pages 3240--3251. IEEE, 2025.

\bibitem[Li et~al.(2026)Li, Zhu, Zeng, Dong, Wu, Zhang, Yang, Ma, Zhang, Shi, et~al.]{li2026videochat3}
Xinhao Li, Yuhan Zhu, Xiangyu Zeng, Yuhao Dong, Haoning Wu, Zhiqiu Zhang, Yuandong Yang, Changlian Ma, Qingyu Zhang, Yansong Shi, et~al.
\newblock Videochat3: Fully open video mllm for efficient and generalist video understanding.
\newblock \emph{arXiv preprint arXiv:2607.14935}, 2026.

\bibitem[Lin et~al.(2024)Lin, Fang, Chen, Wan, Luo, Li, Liu, and Sun]{lin2024streamingbench}
Junming Lin, Zheng Fang, Chi Chen, Zihao Wan, Fuwen Luo, Peng Li, Yang Liu, and Maosong Sun.
\newblock Streamingbench: Assessing the gap for mllms to achieve streaming video understanding.
\newblock \emph{arXiv preprint arXiv:2411.03628}, 2024.

\bibitem[Lin et~al.(2026{\natexlab{a}})Lin, Zhu, Xu, Mao, Liu, Wang, and Pang]{lin2026ost}
Jingli Lin, Chenming Zhu, Runsen Xu, Xiaohan Mao, Xihui Liu, Tai Wang, and Jiangmiao Pang.
\newblock Ost-bench: Evaluating the capabilities of mllms in online spatio-temporal scene understanding.
\newblock \emph{Advances in Neural Information Processing Systems}, 38, 2026{\natexlab{a}}.

\bibitem[Lin et~al.(2026{\natexlab{b}})Lin, Zhang, Wang, Ye, Fu, Liu, Li, and Chen]{lin2026hippomm}
Yueqian Lin, Jingyang Zhang, Qinsi Wang, Hancheng Ye, Yuzhe Fu, Yudong Liu, Hai~Helen Li, and Yiran Chen.
\newblock Hippomm: Hippocampal-inspired multimodal memory for long audiovisual event understanding.
\newblock In \emph{CVPR}, pages 5968--5977, 2026{\natexlab{b}}.

\bibitem[Liu et~al.(2026)Liu, Yu, Chang, Huang, Zhang, Lian, Wang, Xu, Hu, Hou, et~al.]{liu2026watching_videodr}
Chengwen Liu, Xiaomin Yu, Zhuoyue Chang, Zhe Huang, Shuo Zhang, Heng Lian, Kunyi Wang, Rui Xu, Sen Hu, Jianheng Hou, et~al.
\newblock Watching, reasoning, and searching: A video deep research benchmark on open web for agentic video reasoning.
\newblock \emph{arXiv preprint arXiv:2601.06943}, 2026.

\bibitem[Long et~al.(2026)Long, He, Ye, Pan, Lin, Li, Zhao, and Li]{long2025seeing_m3agent}
Lin Long, Yichen He, Wentao Ye, Yiyuan Pan, Yuan Lin, Hang Li, Junbo Zhao, and Wei Li.
\newblock Seeing, listening, remembering, and reasoning: A multimodal agent with long-term memory.
\newblock In \emph{ICLR}, 2026.

\bibitem[Lu et~al.(2026{\natexlab{a}})Lu, Bo, Chen, Li, Guo, Guan, Liu, Xu, Sun, Sun, et~al.]{lu2026aura}
Xudong Lu, Yang Bo, Jinpeng Chen, Shuhan Li, Xintong Guo, Huankang Guan, Fang Liu, Dunyuan Xu, Peiwen Sun, Heyang Sun, et~al.
\newblock Aura: Always-on understanding and real-time assistance via video streams.
\newblock \emph{arXiv preprint arXiv:2604.04184}, 2026{\natexlab{a}}.

\bibitem[Lu et~al.(2026{\natexlab{b}})Lu, Guan, Bo, Chen, Guo, Li, Liu, Sun, Li, Zhang, et~al.]{lu2026phostream}
Xudong Lu, Huankang Guan, Yang Bo, Jinpeng Chen, Xintong Guo, Shuhan Li, Fang Liu, Peiwen Sun, Xueying Li, Wei Zhang, et~al.
\newblock Phostream: Benchmarking real-world streaming for omnimodal assistants in mobile scenarios.
\newblock In \emph{ICML}, 2026{\natexlab{b}}.

\bibitem[Mathew et~al.(2021)Mathew, Karatzas, and Jawahar]{mathew2021docvqa}
Minesh Mathew, Dimosthenis Karatzas, and CV Jawahar.
\newblock Docvqa: A dataset for vqa on document images.
\newblock In \emph{WACV}, pages 2200--2209, 2021.

\bibitem[Narayan et~al.(2025)Narayan, Xu, Cao, Nerella, Patel, Shiee, Grasch, Jia, Yang, and Gan]{narayan2025deepmmsearch}
Kartik Narayan, Yang Xu, Tian Cao, Kavya Nerella, Vishal~M Patel, Navid Shiee, Peter Grasch, Chao Jia, Yinfei Yang, and Zhe Gan.
\newblock Deepmmsearch-r1: Empowering multimodal llms in multimodal web search.
\newblock \emph{arXiv preprint arXiv:2510.12801}, 2025.

\bibitem[Niu et~al.(2025)Niu, Li, Miao, Ge, Zhou, He, Dong, Duan, Ding, Qian, et~al.]{niu2025ovo}
Junbo Niu, Yifei Li, Ziyang Miao, Chunjiang Ge, Yuanhang Zhou, Qihao He, Xiaoyi Dong, Haodong Duan, Shuangrui Ding, Rui Qian, et~al.
\newblock Ovo-bench: How far is your video-llms from real-world online video understanding?
\newblock In \emph{CVPR}, pages 18902--18913, 2025.

\bibitem[{OpenAI}(2026{\natexlab{a}})]{openaigpt55}
{OpenAI}.
\newblock Gpt-5.5 system card.
\newblock \url{https://openai.com/index/gpt-5-5-system-card/}, 2026{\natexlab{a}}.

\bibitem[{OpenAI}(2026{\natexlab{b}})]{openaigpt56}
{OpenAI}.
\newblock Gpt-5.6 system card.
\newblock \url{https://deploymentsafety.openai.com/gpt-5-6/gpt-5-6.pdf}, 2026{\natexlab{b}}.

\bibitem[Panchal et~al.(2024)Panchal, Bhattacharyya, Berger, Mercier, B{\"o}hm, Dietrichkeit, Pourreza, Li, Madan, Lee, et~al.]{panchal2024say_QEVD}
Sunny Panchal, Apratim Bhattacharyya, Guillaume Berger, Antoine Mercier, Cornelius B{\"o}hm, Florian Dietrichkeit, Reza Pourreza, Xuanlin Li, Pulkit Madan, Mingu Lee, et~al.
\newblock What to say and when to say it: Live fitness coaching as a testbed for situated interaction.
\newblock \emph{NeurIPS}, 37:\penalty0 75853--75882, 2024.

\bibitem[Qian et~al.(2025)Qian, Ding, Dong, Zhang, Zang, Cao, Lin, and Wang]{qian2025dispider}
Rui Qian, Shuangrui Ding, Xiaoyi Dong, Pan Zhang, Yuhang Zang, Yuhang Cao, Dahua Lin, and Jiaqi Wang.
\newblock Dispider: Enabling video llms with active real-time interaction via disentangled perception, decision, and reaction.
\newblock In \emph{Proceedings of the Computer Vision and Pattern Recognition Conference}, pages 24045--24055, 2025.

\bibitem[Seed(2026)]{seed2026seed2}
Bytedance Seed.
\newblock Seed2. 0 model card: Towards intelligence frontier for real-world complexity.
\newblock \emph{arXiv preprint arXiv:2607.00248}, 2026.

\bibitem[Shen et~al.(2026)Shen, Tian, Yang, and Liu]{shen2026simple}
Yujiao Shen, Shulin Tian, Jingkang Yang, and Ziwei Liu.
\newblock {A Simple Baseline for Streaming Video Understanding}.
\newblock \emph{arXiv preprint arXiv:2604.02317}, 2026.

\bibitem[Singh et~al.(2025)Singh, Fry, Perelman, Tart, Ganesh, El-Kishky, McLaughlin, Low, Ostrow, Ananthram, et~al.]{singh2025openai}
Aaditya Singh, Adam Fry, Adam Perelman, Adam Tart, Adi Ganesh, Ahmed El-Kishky, Aidan McLaughlin, Aiden Low, AJ Ostrow, Akhila Ananthram, et~al.
\newblock Openai gpt-5 system card.
\newblock \emph{arXiv preprint arXiv:2601.03267}, 2025.

\bibitem[Sun et~al.(2026{\natexlab{a}})Sun, Lang, Wu, Ding, Feng, Liu, Ye, Liu, Liu, Wang, et~al.]{sun2025spacevista}
Peiwen Sun, Shiqiang Lang, Dongming Wu, Yi Ding, Kaituo Feng, Huadai Liu, Zhen Ye, Rui Liu, Yun-Hui Liu, Jianan Wang, et~al.
\newblock Spacevista: All-scale visual spatial reasoning from mm to km.
\newblock In \emph{ICML}, 2026{\natexlab{a}}.

\bibitem[Sun et~al.(2026{\natexlab{b}})Sun, Lu, Liu, Bo, Wu, Guan, Cai, Chen, Guo, Li, et~al.]{sun2026x}
Peiwen Sun, Xudong Lu, Huadai Liu, Yang Bo, Dongming Wu, Huankang Guan, Minghong Cai, Jinpeng Chen, Xintong Guo, Shuhan Li, et~al.
\newblock X-stream: Exploring mllms as multiplexers for multi-stream understanding.
\newblock In \emph{ECCV}, 2026{\natexlab{b}}.

\bibitem[Tao et~al.(2025)Tao, Teng, Su, Fu, Wu, Tao, Liu, Bai, Liu, and Kong]{tao2025mmsearch_plus}
Xijia Tao, Yihua Teng, Xinxing Su, Xinyu Fu, Jihao Wu, Chaofan Tao, Ziru Liu, Haoli Bai, Rui Liu, and Lingpeng Kong.
\newblock Mmsearch-plus: A simple yet challenging benchmark for multimodal browsing agents.
\newblock \emph{arXiv preprint arXiv:2508.21475}, 2025.

\bibitem[Team et~al.(2026)Team, Bai, Bai, Bao, Cai, Cai, Cao, Cao, Chai, Charles, et~al.]{team2026kimi}
Kimi Team, Tongtong Bai, Yifan Bai, Yiping Bao, Jianfeng Cai, Xinyuan Cai, Peizhou Cao, Yuxuan Cao, Ziwei Chai, Y Charles, et~al.
\newblock Kimi k3: Open frontier intelligence.
\newblock \emph{arXiv preprint arXiv:2607.24653}, 2026.

\bibitem[Team(2026)]{qwen35blog}
Qwen Team.
\newblock Qwen3.5: Accelerating productivity with native multimodal agents, 2026.

\bibitem[Wang et~al.(2025{\natexlab{a}})Wang, Feng, Lai, Xu, Li, Ge, Dehghan, Cao, and Huang]{wang2025streambridge}
Haibo Wang, Bo Feng, Zhengfeng Lai, Mingze Xu, Shiyu Li, Weifeng Ge, Afshin Dehghan, Meng Cao, and Ping Huang.
\newblock Streambridge: Turning your offline video large language model into a proactive streaming assistant.
\newblock \emph{arXiv preprint arXiv:2505.05467}, 2025{\natexlab{a}}.

\bibitem[Wang et~al.(2026)Wang, Tan, Zhou, Zhou, Chen, He, Zeng, Cheng, Wang, Qian, et~al.]{wang2026mossvl}
Pengyu Wang, Chenkun Tan, Shaojun Zhou, Qirui Zhou, Yanxin Chen, Xingyang He, Huazheng Zeng, Jijun Cheng, Chenghao Wang, Xiaomeng Qian, et~al.
\newblock Moss-vl technical report.
\newblock \emph{arXiv preprint arXiv:2608.15045}, 2026.

\bibitem[Wang et~al.(2025{\natexlab{b}})Wang, Gao, Gu, Pu, Cui, Wei, Liu, Jing, Ye, Shao, et~al.]{wang2025internvl3}
Weiyun Wang, Zhangwei Gao, Lixin Gu, Hengjun Pu, Long Cui, Xingguang Wei, Zhaoyang Liu, Linglin Jing, Shenglong Ye, Jie Shao, et~al.
\newblock Internvl3. 5: Advancing open-source multimodal models in versatility, reasoning, and efficiency.
\newblock \emph{arXiv preprint arXiv:2508.18265}, 2025{\natexlab{b}}.

\bibitem[Wang et~al.(2024{\natexlab{a}})Wang, Zhang, Zohar, and Yeung-Levy]{wang2024videoagent}
Xiaohan Wang, Yuhui Zhang, Orr Zohar, and Serena Yeung-Levy.
\newblock Videoagent: Long-form video understanding with large language model as agent.
\newblock In \emph{European Conference on Computer Vision}, pages 58--76. Springer, 2024{\natexlab{a}}.

\bibitem[Wang et~al.(2024{\natexlab{b}})Wang, Meng, Wang, Liang, Wei, Zhang, and Zhao]{Wang2024MMDuet}
Yueqian Wang, Xiaojun Meng, Yuxuan Wang, Jianxin Liang, Jiansheng Wei, Huishuai Zhang, and Dongyan Zhao.
\newblock Videollm knows when to speak: Enhancing time-sensitive video comprehension with video-text duet interaction format.
\newblock \emph{ArXiv}, abs/2411.17991, 2024{\natexlab{b}}.

\bibitem[Wang et~al.(2025{\natexlab{c}})Wang, Liu, Wang, Xu, Wan, Zhang, and Zhao]{wang2025mmduet2}
Yueqian Wang, Songxiang Liu, Disong Wang, Nuo Xu, Guanglu Wan, Huishuai Zhang, and Dongyan Zhao.
\newblock Mmduet2: Enhancing proactive interaction of video mllms with multi-turn reinforcement learning.
\newblock \emph{arXiv preprint arXiv:2512.06810}, 2025{\natexlab{c}}.

\bibitem[Wang et~al.(2025{\natexlab{d}})Wang, Meng, Wang, Zhang, and Zhao]{wang2025proactivevideoqa}
Yueqian Wang, Xiaojun Meng, Yifan Wang, Huishuai Zhang, and Dongyan Zhao.
\newblock Proactivevideoqa: A comprehensive benchmark evaluating proactive interactions in video large language models.
\newblock \emph{arXiv preprint arXiv:2507.09313}, 2025{\natexlab{d}}.

\bibitem[Wang et~al.(2025{\natexlab{e}})Wang, Wang, Chen, Wu, Zhao, and Zheng]{wang2025omnimmi}
Yuxuan Wang, Yueqian Wang, Bo Chen, Tong Wu, Dongyan Zhao, and Zilong Zheng.
\newblock Omnimmi: A comprehensive multi-modal interaction benchmark in streaming video contexts.
\newblock In \emph{CVPR}, pages 18925--18935, 2025{\natexlab{e}}.

\bibitem[Wu et~al.(2025{\natexlab{a}})Wu, Liu, Hung, and Duan]{wu2025spatial}
Diankun Wu, Fangfu Liu, Yi-Hsin Hung, and Yueqi Duan.
\newblock Spatial-mllm: Boosting mllm capabilities in visual-based spatial intelligence.
\newblock \emph{arXiv preprint arXiv:2505.23747}, 2025{\natexlab{a}}.

\bibitem[Wu et~al.(2024{\natexlab{a}})Wu, Li, Chen, and Li]{wu2024longvideobench}
Haoning Wu, Dongxu Li, Bei Chen, and Junnan Li.
\newblock {LongVideoBench: A Benchmark for Long-context Interleaved Video-Language Understanding}.
\newblock In \emph{NeurIPS}, 2024{\natexlab{a}}.

\bibitem[Wu et~al.(2025{\natexlab{b}})Wu, Deng, Li, Liu, You, Li, Ma, and Liu]{wu2025mmsearch}
Jinming Wu, Zihao Deng, Wei Li, Yiding Liu, Bo You, Bo Li, Zejun Ma, and Ziwei Liu.
\newblock Mmsearch-r1: Incentivizing lmms to search.
\newblock \emph{arXiv preprint arXiv:2506.20670}, 2025{\natexlab{b}}.

\bibitem[Wu et~al.(2024{\natexlab{b}})Wu, Chen, Pan, Liu, Liu, Dai, Gao, Ma, Wu, Wang, et~al.]{wu2024deepseek}
Zhiyu Wu, Xiaokang Chen, Zizheng Pan, Xingchao Liu, Wen Liu, Damai Dai, Huazuo Gao, Yiyang Ma, Chengyue Wu, Bingxuan Wang, et~al.
\newblock Deepseek-vl2: Mixture-of-experts vision-language models for advanced multimodal understanding.
\newblock \emph{arXiv preprint arXiv:2412.10302}, 2024{\natexlab{b}}.

\bibitem[Xu et~al.(2025{\natexlab{a}})Xu, Guo, He, Hu, He, Bai, Chen, Wang, Fan, Dang, Zhang, Wang, Chu, and Lin]{xu2025qwen25omnitechnicalreport}
Jin Xu, Zhifang Guo, Jinzheng He, Hangrui Hu, Ting He, Shuai Bai, Keqin Chen, Jialin Wang, Yang Fan, Kai Dang, Bin Zhang, Xiong Wang, Yunfei Chu, and Junyang Lin.
\newblock Qwen2.5-omni technical report, 2025{\natexlab{a}}.

\bibitem[Xu et~al.(2025{\natexlab{b}})Xu, Guo, Hu, Chu, Wang, He, Wang, Shi, He, Zhu, Lv, Wang, Guo, Wang, Ma, Zhang, Zhang, Hao, Guo, Yang, Zhang, Ma, Wei, Bai, Chen, Liu, Wang, Yang, Liu, Ren, Zheng, Men, Zhou, Yu, Yang, Yu, Zhou, and Lin]{xu2025qwen3omnitechnicalreport}
Jin Xu, Zhifang Guo, Hangrui Hu, Yunfei Chu, Xiong Wang, Jinzheng He, Yuxuan Wang, Xian Shi, Ting He, Xinfa Zhu, Yuanjun Lv, Yongqi Wang, Dake Guo, He Wang, Linhan Ma, Pei Zhang, Xinyu Zhang, Hongkun Hao, Zishan Guo, Baosong Yang, Bin Zhang, Ziyang Ma, Xipin Wei, Shuai Bai, Keqin Chen, Xuejing Liu, Peng Wang, Mingkun Yang, Dayiheng Liu, Xingzhang Ren, Bo Zheng, Rui Men, Fan Zhou, Bowen Yu, Jianxin Yang, Le Yu, Jingren Zhou, and Junyang Lin.
\newblock Qwen3-omni technical report, 2025{\natexlab{b}}.

\bibitem[Xu et~al.(2025{\natexlab{c}})Xu, Xiao, Chen, He, Peng, Lu, and Han]{xu2025streamingvlm}
Ruyi Xu, Guangxuan Xiao, Yukang Chen, Liuning He, Kelly Peng, Yao Lu, and Song Han.
\newblock Streamingvlm: Real-time understanding for infinite video streams.
\newblock \emph{arXiv preprint arXiv:2510.09608}, 2025{\natexlab{c}}.

\bibitem[Xun et~al.(2025)Xun, Tao, Li, Shi, Lin, Zhu, Yan, Li, Zhang, Wang, et~al.]{xun2025rtv}
Shuhang Xun, Sicheng Tao, Jungang Li, Yibo Shi, Zhixin Lin, Zhanhui Zhu, Yibo Yan, Hanqian Li, Linghao Zhang, Shikang Wang, et~al.
\newblock Rtv-bench: Benchmarking mllm continuous perception, understanding and reasoning through real-time video.
\newblock \emph{arXiv preprint arXiv:2505.02064}, 2025.

\bibitem[Yang et~al.(2025{\natexlab{a}})Yang, Liu, Guo, Dong, Zhang, Zhang, Wang, Zhou, Xie, Wang, et~al.]{yang2025egolife}
Jingkang Yang, Shuai Liu, Hongming Guo, Yuhao Dong, Xiamengwei Zhang, Sicheng Zhang, Pengyun Wang, Zitang Zhou, Binzhu Xie, Ziyue Wang, et~al.
\newblock Egolife: Towards egocentric life assistant.
\newblock In \emph{CVPR}, pages 28885--28900, 2025{\natexlab{a}}.

\bibitem[Yang et~al.(2025{\natexlab{b}})Yang, Hu, Du, Xue, Qian, Wu, Yang, Dong, and Xu]{yang2025svbench}
Zhenyu Yang, Yuhang Hu, Zemin Du, Dizhan Xue, Shengsheng Qian, Jiahong Wu, Fan Yang, Weiming Dong, and Changsheng Xu.
\newblock Svbench: A benchmark with temporal multi-turn dialogues for streaming video understanding.
\newblock \emph{arXiv preprint arXiv:2502.10810}, 2025{\natexlab{b}}.

\bibitem[Yang et~al.(2025{\natexlab{c}})Yang, Zhang, Hu, Wang, Qian, Wen, Yang, Gao, Dong, and Xu]{yang2025livestar}
Zhenyu Yang, Kairui Zhang, Yuhang Hu, Bing Wang, Shengsheng Qian, Bin Wen, Fan Yang, Tingting Gao, Weiming Dong, and Changsheng Xu.
\newblock Livestar: Live streaming assistant for real-world online video understanding.
\newblock \emph{arXiv preprint arXiv:2511.05299}, 2025{\natexlab{c}}.

\bibitem[Yao et~al.(2026)Yao, Zhou, Yang, Qin, Hou, Liang, Wang, Cao, Ye, Xie, et~al.]{yao2026joyai}
Dingyu Yao, Junhao Zhou, Chenxu Yang, Chuanyu Qin, Haowen Hou, Zheming Liang, Congcong Wang, Yuhang Cao, Shenglong Ye, Shuai Xie, et~al.
\newblock Joyai-vl-interaction: Real-time vision-language interaction intelligence.
\newblock \emph{arXiv preprint arXiv:2606.14777}, 2026.

\bibitem[Yao et~al.(2025)Yao, Li, Wei, Li, Ren, Liu, Ouyang, Wang, Li, Li, Kong, Liu, Zhang, and Sun]{Yao2025TimeChatOnline}
Linli Yao, Yicheng Li, Yuancheng Wei, Lei Li, Shuhuai Ren, Yuanxin Liu, Kun Ouyang, Lean Wang, Shicheng Li, Sida Li, Lingpeng Kong, Qi Liu, Yuanxing Zhang, and Xu Sun.
\newblock Timechat-online: 80\% visual tokens are naturally redundant in streaming videos.
\newblock \emph{ACM MM}, 2025.

\bibitem[Yu et~al.(2025)Yu, Wang, Wang, Huang, Ma, He, Cai, Chen, Huang, Zhao, et~al.]{yu2025minicpm}
Tianyu Yu, Zefan Wang, Chongyi Wang, Fuwei Huang, Wenshuo Ma, Zhihui He, Tianchi Cai, Weize Chen, Yuxiang Huang, Yuanqian Zhao, et~al.
\newblock Minicpm-v 4.5: Cooking efficient mllms via architecture, data, and training recipe.
\newblock \emph{arXiv preprint arXiv:2509.18154}, 2025.

\bibitem[Yuan et~al.(2025)Yuan, Liu, Zhou, Qian, Shu, Sebe, Wen, and Dou]{yuan2025VideoDeepResearch}
Huaying Yuan, Zheng Liu, Junjie Zhou, Hongjin Qian, Yan Shu, Nicu Sebe, Ji-Rong Wen, and Zhicheng Dou.
\newblock Think with videos for agentic long-video understanding, 2025.

\bibitem[Zeng et~al.(2025)Zeng, Qiu, Zhang, Li, Wang, Li, Yan, Tian, Tian, Zhao, Wang, and Wang]{zeng2025streamforest}
Xiangyu Zeng, Kefan Qiu, Qingyu Zhang, Xinhao Li, Jing Wang, Jiaxin Li, Ziang Yan, Kun Tian, Meng Tian, Xinhai Zhao, Yi Wang, and Limin Wang.
\newblock {StreamForest: Efficient Online Video Understanding with Persistent Event Memory}.
\newblock In \emph{NeurIPS}, 2025.

\bibitem[Zhang et~al.(2026{\natexlab{a}})Zhang, Yao, Wu, Wu, Lian, Geng, Chen, Yuan, and Heng]{VideoGAIA}
Fan Zhang, Guangming Yao, Jinyang Wu, Hao Wu, Zheng Lian, Xinyu Geng, Jingdong Chen, Yi Yuan, and Pheng-Ann Heng.
\newblock Videogaia: A benchmark for general ai assistants on agentic video understanding, 2026{\natexlab{a}}.

\bibitem[Zhang et~al.(2025{\natexlab{a}})Zhang, Gu, Li, Ma, Bai, Zhang, Zhang, Zhou, He, and Tang]{zhang2025thinking}
Haoji Zhang, Xin Gu, Jiawen Li, Chixiang Ma, Sule Bai, Chubin Zhang, Bowen Zhang, Zhichao Zhou, Dongliang He, and Yansong Tang.
\newblock Thinking with videos: Multimodal tool-augmented reinforcement learning for long video reasoning.
\newblock \emph{arXiv preprint arXiv:2508.04416}, 2025{\natexlab{a}}.

\bibitem[Zhang et~al.(2025{\natexlab{b}})Zhang, Wang, Tang, Liu, Feng, and Jin]{zhang2025flashvstream}
Haoji Zhang, Yiqin Wang, Yansong Tang, Yong Liu, Jiashi Feng, and Xiaojie Jin.
\newblock {Flash-VStream: Efficient Real-Time Understanding for Long Video Streams}.
\newblock In \emph{ICCV}, 2025{\natexlab{b}}.

\bibitem[Zhang et~al.(2024)Zhang, Jiang, Zhang, Lin, Guo, Qiu, Zhou, Lu, Chang, Qiao, et~al.]{zhang2024mathverse}
Renrui Zhang, Dongzhi Jiang, Yichi Zhang, Haokun Lin, Ziyu Guo, Pengshuo Qiu, Aojun Zhou, Pan Lu, Kai-Wei Chang, Yu Qiao, et~al.
\newblock Mathverse: Does your multi-modal llm truly see the diagrams in visual math problems?
\newblock In \emph{ECCV}, pages 169--186. Springer, 2024.

\bibitem[Zhang et~al.(2026{\natexlab{b}})Zhang, Jia, Guo, Li, Li, Li, and Lu]{zhang2026deep}
Xiaoyi Zhang, Zhaoyang Jia, Zongyu Guo, Jiahao Li, Bin Li, Houqiang Li, and Yan Lu.
\newblock Deep video discovery: Agentic search with tool use for long-form video understanding.
\newblock \emph{Advances in Neural Information Processing Systems}, 38:\penalty0 89863--89895, 2026{\natexlab{b}}.

\bibitem[Zhang et~al.(2026{\natexlab{c}})Zhang, Li, Zhu, Wang, Wu, Yu, Chu, Lu, and Jia]{zhang2026streamarena}
Xichen Zhang, Guankai Li, Yinghao Zhu, Shijian Wang, Sitong Wu, Shaozuo Yu, Meng Chu, Yuan Lu, and Jiaya Jia.
\newblock Streamarena: Toward continuous, interactive, and long-horizon agentic streaming video understanding, 2026{\natexlab{c}}.

\bibitem[Zheng et~al.(2023)Zheng, Chiang, Sheng, Zhuang, Wu, Zhuang, Lin, Li, Li, Xing, et~al.]{zheng2023judging}
Lianmin Zheng, Wei-Lin Chiang, Ying Sheng, Siyuan Zhuang, Zhanghao Wu, Yonghao Zhuang, Zi Lin, Zhuohan Li, Dacheng Li, Eric Xing, et~al.
\newblock Judging llm-as-a-judge with mt-bench and chatbot arena.
\newblock \emph{NeurIPS}, 36:\penalty0 46595--46623, 2023.

\bibitem[Zhou et~al.(2025)Zhou, Shu, Zhao, Wu, Liang, Xiao, Qin, Yang, Xiong, Zhang, et~al.]{zhou2025mlvu}
Junjie Zhou, Yan Shu, Bo Zhao, Boya Wu, Zhengyang Liang, Shitao Xiao, Minghao Qin, Xi Yang, Yongping Xiong, Bo Zhang, et~al.
\newblock Mlvu: Benchmarking multi-task long video understanding.
\newblock In \emph{Proceedings of the IEEE/CVF Conference on Computer Vision and Pattern Recognition}, pages 13691--13701, 2025.

\end{thebibliography}
}

\end{document}